\PassOptionsToPackage{table}{xcolor}
\PassOptionsToPackage{headheight=52pt}{geometry}
\documentclass{amap}
\usepackage{amsmath,amssymb,tabularx,enumitem,adjustbox,needspace,tikz}

\usepackage{graphicx}
\usepackage{subcaption}

\usetikzlibrary{arrows.meta,positioning}
\setlist[itemize]{leftmargin=16pt,itemsep=2pt,topsep=3pt}
\setlist[enumerate]{leftmargin=18pt,itemsep=2pt,topsep=3pt}
\newcolumntype{Y}{>{\raggedright\arraybackslash}X}
\newcolumntype{P}[1]{>{\raggedright\arraybackslash}p{#1}}
\newcommand{\project}{ABot-Sim~0}

\newcommand{\blocktitle}[1]{\noindent\textbf{#1}\ }
\DeclareFontShape{T1}{amap}{b}{n}{<-> s * [1] amap/amap}{}
\DeclareFontShape{T1}{amap}{bx}{n}{<-> s * [1] amap/amap}{}
\hypersetup{pdftitle={ABot-Sim 0: From Sim-Ready 3D Assets to Real-World Robotic Manipulation},pdfauthor={AMAP CV Lab}}
\title{ABot-Sim 0: From Sim-Ready 3D Assets\\ to Real-World Robotic Manipulation}
\author{AMAP CV Lab}
\abstract{
Learning manipulation policies that generalize across objects and environments requires diverse interaction data at scale.
Real-world data collection is costly due to the substantial robot time, skilled labor, and repeated scene setup involved.
Simulation offers a scalable alternative through the reuse and reconfiguration of virtual environments, but effective policy transfer depends on how well these environments capture task-relevant visual and physical characteristics.
We introduce \project{}, a unified simulation platform for robotic manipulation that integrates interactive environment construction, scalable demonstration generation, and policy evaluation.
We construct objects and indoor environments using a component-based approach that preserves fine-grained geometric and visual details while supporting part-level interaction and flexible scene reconfiguration.
As part of this work, we release a curated collection of 3,520 3D object models and 34 editable indoor environments.
We complement VR-based teleoperation with an automated pipeline that uses task programs written and validated by an agent to generate diverse manipulation trajectories at scale.
Our experiments span three primary manipulation tasks and two robot platforms.
Using only simulated demonstrations for task-specific fine-tuning, we achieve real-world success rates exceeding 90\% on both Shelf Stocking and Shelf Picking.
With the number of real-world demonstrations held fixed, adding simulated demonstrations improves success rates across all three tasks.
\par\vspace{2mm}
}
\checkdata[Project Page]{\url{https://abot-world.amap.com/simulation-assets}}
\begin{document}
\maketitle
\begin{figure}[htbp]
\centering
\includegraphics[width=\linewidth]{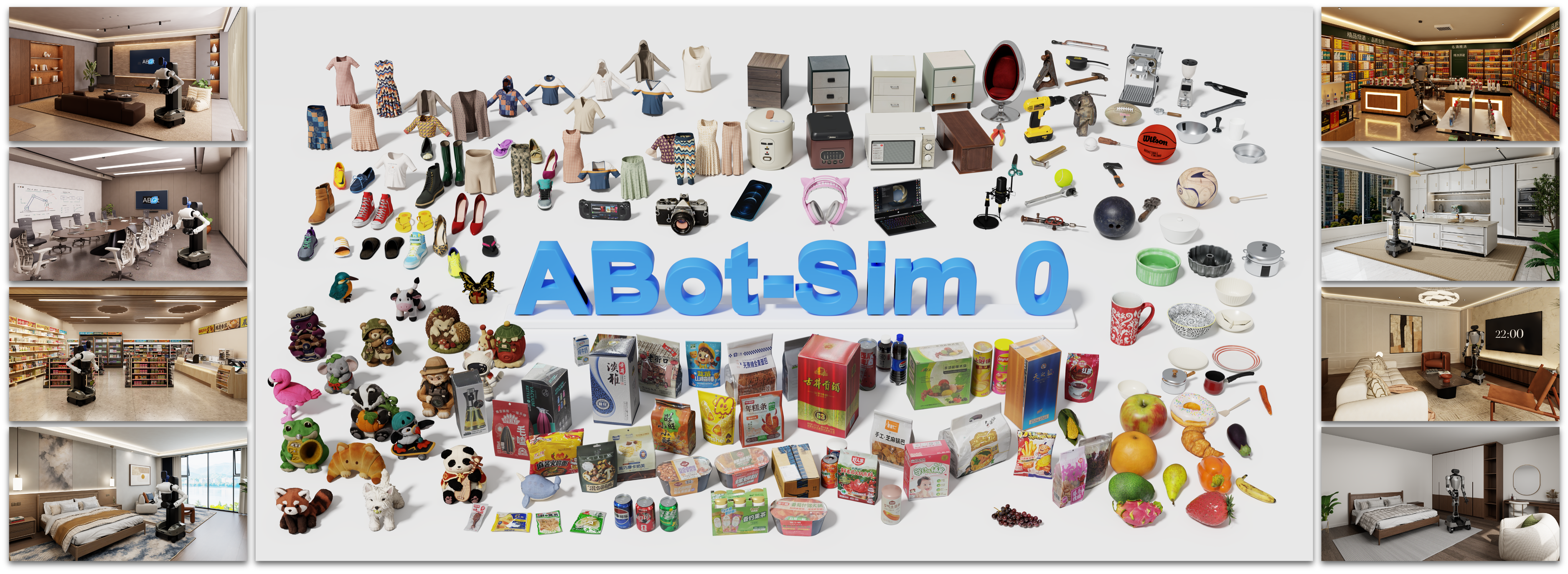}
\caption{Representative 3D objects and indoor environments from \project{}.
The center panel highlights the diversity of the object collection in terms of geometry, materials, and textures. The side panels showcase indoor environments spanning residential, commercial, and office settings.}
\label{fig:overview}
\end{figure}

\clearpage
\clearpage
\section{Introduction}
\label{sec:introduction}

A major challenge in scaling embodied AI is the cost of interacting with the physical world.
Simulation offers a way to generate large volumes of interaction data at low marginal cost, providing diverse experience for pretraining and targeted demonstrations for task-specific post-training~\citep{nasiriany2026robocasa365}.
As simulation more closely captures the visual and physical properties of the real world, its potential extends beyond data generation.
With sufficient agreement between simulated and real-world performance, policies could be evaluated entirely in simulation, eliminating the need for costly and time-consuming physical trials.
Ultimately, a policy trained and validated in a virtual replica of a target environment could be deployed directly in its real-world counterpart, without ever bringing a physical robot to the site for data collection.

To support reliable policy evaluation and transfer, simulation needs to capture the visual and physical characteristics of real-world environments that are relevant to the task.
Robots rely on visual observations to identify objects, estimate their spatial relationships, and plan their actions.
As robots interact with their surroundings, the geometry and physical properties of objects govern their response to contact, which in turn shapes subsequent observations and actions.
Discrepancies between simulation and reality in either visual perception or physical interaction can contribute to the sim-to-real gap.
Beyond reproducing individual environments, training policies that generalize across diverse settings also requires broad coverage of objects, scenes, and task configurations.
Meeting these requirements calls for high-quality, reusable 3D assets at both the object and scene levels, along with tools for building and reconfiguring interactive environments.
At the object level, SAPIEN~\citep{xiang2020sapien} demonstrates how modeling individual parts and their kinematic relationships enables interaction with articulated objects.
At the scene level, RoboCasa~\citep{nasiriany2024robocasa} and Genie Sim~3.0~\citep{yin2026geniesim} combine extensive asset collections with configurable environments to support large-scale data generation across diverse manipulation tasks.
With the growing use of simulated data in robot learning, it is increasingly important to understand how effectively simulated demonstrations can support policy learning and transfer to the real world, both on their own and in combination with real-world demonstrations.

\begin{figure}[htbp]
    \centering
    \includegraphics[width=0.9\linewidth]{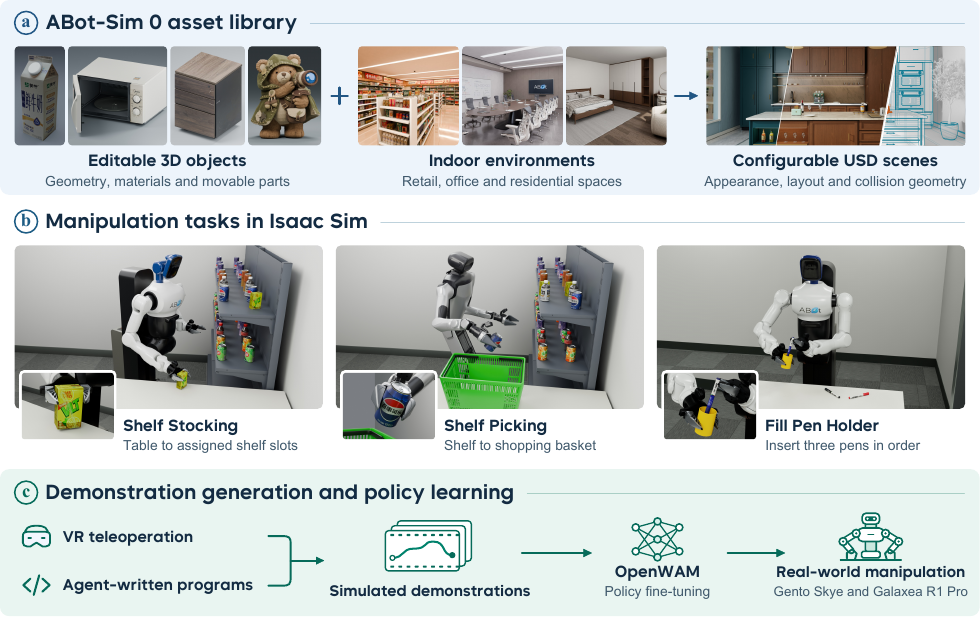}
    \caption{Overview of the \project{} platform.
    (a) Editable 3D objects and indoor environments are assembled into configurable simulation scenes.
    (b) Manipulation tasks are constructed in NVIDIA Isaac Sim~\citep{nvidia_isaac_sim}, including Shelf Stocking, Shelf Picking, and Fill Pen Holder.
    (c) Simulated demonstrations from VR teleoperation or agent-written task programs are used to fine-tune policies for evaluation on physical robots.}
    \label{fig:abot-sim-platform}
\end{figure}

To this end, we introduce \project{}, a unified simulation platform for building interactive environments, generating demonstrations at scale, and evaluating robotic manipulation policies (Figure~\ref{fig:abot-sim-platform}).
Our component-based modeling framework supports the creation of both 3D objects and indoor environments, with representative examples shown in Figure~\ref{fig:overview}.
For objects, we preserve fine-grained geometry and surface textures while modeling movable parts separately to support interaction.
For indoor environments, we reconstruct the spatial layout and keep furniture and fixtures individually editable, allowing users to vary object placement, materials, and lighting without rebuilding the scene.
We use this framework to recreate the workspaces for Shelf Stocking, Shelf Picking, and Fill Pen Holder in NVIDIA Isaac Sim~\citep{nvidia_isaac_sim}.
In these environments, demonstrations can be collected through virtual reality (VR) teleoperation or generated automatically by executing reusable task programs.
For task-specific fine-tuning, we use real-world demonstrations, simulated demonstrations, or a combination of the two.
We then evaluate the resulting policies on two robot platforms in the corresponding real-world environments.
Additional experiments assess the effectiveness of automatically generated demonstrations for policy learning and the impact of asset representation on sim-to-real transfer.

Our contributions are threefold:
\begin{itemize}
    \item \textbf{An open 3D asset library for robotic manipulation.}
    We release a curated collection of 3,520 3D object models and 34 editable indoor environments spanning residential, commercial, and office settings.
    These assets support part-level interaction and flexible scene reconfiguration across manipulation tasks.

    \item \textbf{Scalable demonstration generation.}
    We develop an automated trajectory generation pipeline in which an agent writes and validates task programs in simulation.
    These programs are then reused under varying initial conditions to generate demonstrations at scale.

    \item \textbf{Simulation data for real-world robot learning.}
    Across three primary manipulation tasks and two robot platforms, we demonstrate effective sim-to-real transfer using simulated demonstrations alone for task-specific fine-tuning.
    We further show that incorporating simulated data can improve real-world task success under a fixed real-data budget.
\end{itemize}

\Needspace{0.60\textheight}
\section{Related Work}
\label{sec:related}

\subsection{Simulation Assets and Environments}
\label{sec:relatedassets}

Simulation resources for robotic manipulation range from 3D object libraries to interactive environments. Google Scanned Objects~\citep{downs2022google} provides textured scans of household items, while Amazon Berkeley Objects~\citep{collins2022abo} pairs product photographs with artist-created models and physically based materials. For articulated objects, PartNet-Mobility~\citep{xiang2020sapien} annotates movable parts and their ranges of motion. NVIDIA's SimReady specification~\citep{nvidia2026simready} describes how to encode semantic labels and physical properties in OpenUSD assets, and SimReady Central~\citep{nvidia2026simreadycentral} indexes these assets across collections. At the scene level, \mbox{RoboCasa365}~\citep{nasiriany2026robocasa365} combines kitchen layouts with different styles, while NVIDIA's SimReady Warehouse~\citep{nvidia2025simreadywarehouse} provides a complete warehouse scene with reusable components. Genie Sim~3.0~\citep{yin2026geniesim} uses natural language instructions to select and arrange objects from a library that includes food and beverages, toys, and kitchenware. The library provides collision geometry, mass properties, and texture variants. BEHAVIOR-1K~\citep{li2024behavior1k} defines everyday activities through initial and goal conditions, allowing OmniGibson to generate multiple valid starting configurations for the same activity.

\subsection{Demonstration Collection and Generation}
\label{sec:relatedlearning}

DROID~\citep{khazatsky2024droid} and AgiBot World~\citep{agibot2025world} provide large collections of manipulation trajectories recorded through teleoperation in diverse real-world environments.
Open X-Embodiment~\citep{openx2023embodiment} brings together datasets from different robot platforms in a common format.
Because real-world data collection requires substantial human effort and robot time, researchers also use simulation to supplement real-world demonstrations.
Genie Sim~3.0~\citep{yin2026geniesim}, for example, supports both virtual reality (VR) teleoperation and automated trajectory generation through motion planning.
One way to generate demonstrations at scale is to adapt recorded motions to new scene configurations.
RoboCasa~\citep{nasiriany2024robocasa} uses MimicGen~\citep{mandlekar2023mimicgen} to adapt segments of human demonstrations to new object poses.
DexMimicGen~\citep{jiang2025dexmimicgen} extends this approach to coordinated manipulation with two dexterous hands, while SimScale~\citep{dai2026simscale} adapts a single human demonstration recorded in simulation to variations in object geometry and pose.
Another approach is to synthesize reusable task programs.
RAPID~\citep{liu2026rapid} derives a program from a single human demonstration, while RoboTwin~2.0~\citep{chen2025robotwin} generates task code from language instructions and refines it using execution logs and visual feedback from simulation.
ORCAs~\citep{sato2026orcas} uses coding agents to develop and validate task and motion planning programs that can then generate demonstrations in batches without further calls to the agents.

\subsection{Robot Manipulation Policies}
\label{sec:relatedpolicies}

Vision-language-action (VLA) models map visual observations and language instructions to discrete action tokens~\citep{zitkovich2023rt2,kim2025openvla} or continuous action sequences~\citep{black2025pi0}.
Video prediction supports action generation~\citep{shen2025videovla} and planning~\citep{du2023unipi}, while world action models (WAMs) jointly predict actions and future observations~\citep{zhu2025uwm,wang2026openwam}.
Language models can compose control primitives into programs~\citep{liang2023codeaspolicies} or construct 3D value maps for motion planning~\citep{huang2023voxposer}.
Robot-use agents (RUAs) interact with robotic middleware~\citep{chu2026openrua}, invoke perception and control tools~\citep{yuan2026unirobotagent,yang2026ora}, or specify motion targets directly~\citep{zhang2026unexpected,tang2026pear}.
In imitation learning, recorded actions serve as training targets~\citep{zitkovich2023rt2,kim2025openvla,black2025pi0}.
When trajectory quality varies, policies can condition action generation on estimated advantages~\citep{amin2026pi06} or episode metadata~\citep{physicalintelligence2026pi07}.
Video frames recorded alongside the actions can also serve as prediction targets~\citep{physicalintelligence2026pi1}.
OpenWAM-$\alpha$~\citep{wang2026openwam}, for example, uses shared attention to jointly denoise future frames and corresponding actions.
Simulation supports learning from both demonstrations and direct interaction.
GR00T N1~\citep{nvidia2025gr00tn1} combines simulated trajectories, real-robot demonstrations, and human videos during pretraining.
Fast-RUA~\citep{guo2026fastrua} refines an imitation policy through reinforcement learning in simulation, while PEAR~\citep{tang2026pear} learns from binary task rewards without demonstrations.
During closed-loop execution, feedback guides subtask selection~\citep{physicalintelligence2025pi05}, reasoning~\citep{gemini2025robotics15,amazonfar2026ora}, and program revision~\citep{fu2026capx}.
WAMs may restrict video prediction to training~\citep{yuan2026fastwam}, replace predictions with observations between action chunks~\citep{ye2026dreamzero}, or predict future frames during action execution~\citep{li2026lingbotva,zhang2026lingbotva2}.
In closed-loop simulation, an object's appearance and its physical response to contact jointly shape the visual feedback that guides subsequent actions.

\Needspace{8\baselineskip}
\section{The \project{} Asset Library}
\label{sec:assets}

\subsection{Library Overview}
\label{sec:inventory}

\blocktitle{Asset composition.}
We release a curated selection of 3,520 3D object models and 34 editable indoor environments from the \project{} asset library.
We organize the object models using a two-level taxonomy comprising 14 primary categories based on typical use and 423 distinct object types (Table~\ref{tab:inventory}).
The collection spans everyday items such as clothing, kitchenware, and toys, as well as tools and equipment for industrial, retail, and warehouse operations.
The indoor environments span seven categories defined by the primary function of each space (Table~\ref{tab:scene_inventory}).
Each environment provides a spatial layout with individually editable furniture and fixtures.
Object models can be reused across scenes, and a single scene can support multiple task configurations through variations in object selection and placement.

\begin{figure}[htbp]
\centering
\includegraphics[width=0.95\linewidth]{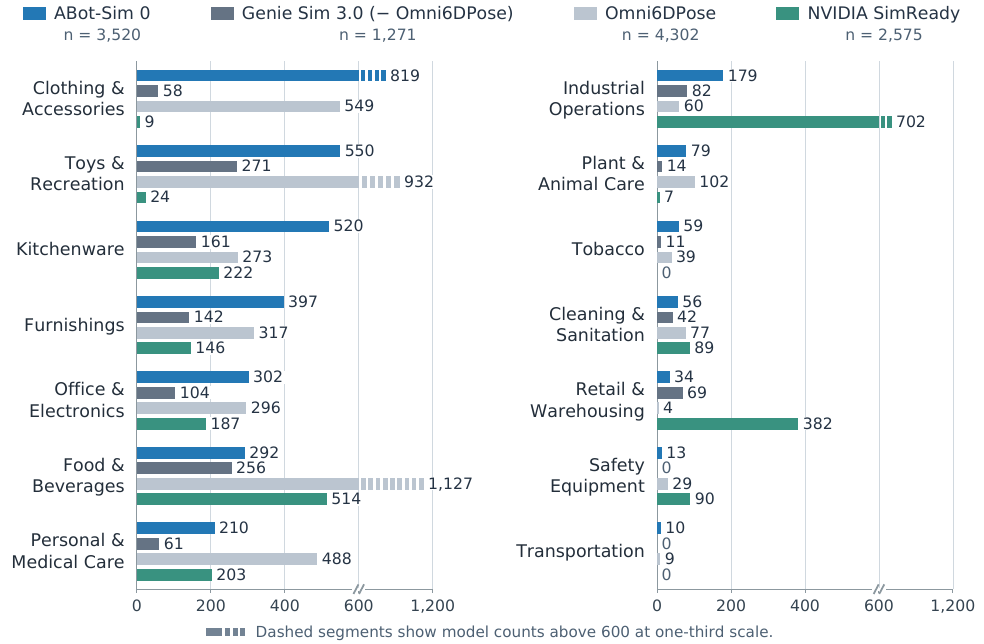}
\caption{Object model counts across 14 primary categories in \project{}, Genie Sim~3.0~\citep{yin2026geniesim}, and NVIDIA SimReady~\citep{nvidiaSimReadyAssets}. For Genie Sim~3.0, the 4,302 models from Omni6DPose~\citep{zhang2024omni6dpose} are shown separately from the remaining 1,271 models.}
\label{fig:categorycoverage}
\end{figure}

\blocktitle{Object diversity and coverage.}
We collected 2,145 models (60.9\%) in-house, obtained 767 (21.8\%) directly from free and open-source collections, and adapted 608 (17.3\%) from existing open-source models.\footnote{Free and open-source assets are publicly available in source form at no cost under licenses permitting use, modification, and redistribution.
Our adaptations modify, optimize, or extend these assets under their original licenses.}
As shown in Table~\ref{tab:inventory}, Clothing \& Accessories accounts for the largest share of the released \project{} models (23.3\%) and spans 24 object types.
Food \& Beverages accounts for 8.3\% of the models yet covers 76 distinct object types, the most of any category.
Figure~\ref{fig:categorycoverage} compares the object inventories of \project{}, Genie Sim 3.0~\citep{yin2026geniesim}, and NVIDIA SimReady~\citep{nvidiaSimReadyAssets} using the same 14 primary categories.
The Genie Sim 3.0 inventory contains 5,573 object models, of which 4,302 originate from Omni6DPose~\citep{zhang2024omni6dpose}.
Among the three libraries, \project{} has the most models in both Clothing \& Accessories (819) and Kitchenware (520).
Its coverage extends to other everyday categories, including Toys \& Recreation, Furnishings, and Office \& Electronics, each with more than 300 models.
Food \& Beverages and Toys \& Recreation are the two largest categories in both source groups of Genie Sim 3.0.
NVIDIA SimReady shows a stronger emphasis on industrial and logistics-related assets, with 1,084 models across Industrial Operations and Retail \& Warehousing.

\begin{table}[htbp]
\centering
\small
\caption{Object models and distinct object types by primary category in \project{}.}
\label{tab:inventory}
\setlength{\tabcolsep}{4pt}
\begin{tabularx}{\linewidth}{@{}l Y rrr@{}}
\toprule
Primary category & Representative examples & Object types & Models & Share \\
\midrule
Clothing \& Accessories & Shoe, Dress, Umbrella & 24 & 819 & 23.3\% \\
Toys \& Recreation & Plush Toy, Soccer Ball, Game Console & 64 & 550 & 15.6\% \\
Kitchenware & Cup, Bowl, Kitchen Knife & 41 & 520 & 14.8\% \\
Furnishings & Chair, Table, Sofa & 49 & 397 & 11.3\% \\
Office \& Electronics & USB Flash Drive, Laptop, Keyboard & 46 & 302 & 8.6\% \\
Food \& Beverages & Biscuit, Cake, Wine & 76 & 292 & 8.3\% \\
Personal \& Medical Care & Toothpaste, Body Wash, Wheelchair & 39 & 210 & 6.0\% \\
Industrial Operations & Hammer, Screwdriver, Drill & 23 & 179 & 5.1\% \\
Plant \& Animal Care & Shovel, Plant Pot, Pet Bowl & 22 & 79 & 2.2\% \\
Tobacco & Cigarettes, Cigarette Case & 2 & 59 & 1.7\% \\
Cleaning \& Sanitation & Laundry Detergent, Bleach, Cleaning Cloth & 17 & 56 & 1.6\% \\
Retail \& Warehousing & Cardboard Box, Shopping Basket, Cash Register & 8 & 34 & 1.0\% \\
Safety Equipment & Fire Extinguisher, Goggles, Life Jacket & 6 & 13 & 0.4\% \\
Transportation & Traffic Signal, Motorcycle, Bicycle & 6 & 10 & 0.3\% \\
\midrule
\textbf{Total} && \textbf{423} & \textbf{3,520} & \textbf{100.0\%} \\
\bottomrule
\end{tabularx}
\par\smallskip
\begin{minipage}{\linewidth}
\footnotesize
Object types are counted using distinct secondary labels. Percentages may not sum to 100\% due to rounding.
\end{minipage}
\end{table}

\FloatBarrier

\blocktitle{Scene coverage and applications.}
The editable indoor environments in \project{} allow us to configure different manipulation tasks within the same spatial layout by selecting and arranging objects from our library.
As shown in Table~\ref{tab:scene_inventory}, the Residential, Retail, and Workspace categories together account for 25 of the 34 released scenes (73.5\%).
In retail settings, products packaged in bags, boxes, cans, and bottles provide diverse geometric and visual characteristics for product identification, picking, and stocking.
Within a fixed shelf layout, users can vary product selection, placement, and the arrangement of surrounding items to construct different task configurations.
In residential and office settings, kitchenware, storage containers, and stationery can be arranged across different furniture layouts to support tasks such as tabletop organization, object sorting, and storage.
In our experiments, we use these assets to generate simulated demonstrations and study sim-to-real transfer for \textit{Shelf Stocking}, \textit{Shelf Picking}, and \textit{Fill Pen Holder}.

\begin{table}[htbp]
\centering
\small
\caption{Distribution of indoor environments across seven functional categories in \project{}.}
\label{tab:scene_inventory}
\setlength{\tabcolsep}{4pt}
\renewcommand{\arraystretch}{1.15}
\begin{tabularx}{\linewidth}{@{}l Y r@{}}
\toprule
Scene category & Representative space types & Scenes \\
\midrule
Residential & Kitchens, living rooms, bedrooms, apartments, laundry rooms & 12 \\
Retail & Convenience stores, supermarkets, specialty stores & 8 \\
Workspace & Meeting rooms, private offices, studies & 5 \\
Hospitality & Guest rooms, hotel reception areas, elevator lobbies & 4 \\
Public Areas & Reception lobbies & 2 \\
Exhibition & Technology and industrial exhibition halls & 2 \\
Food Service & Restaurants & 1 \\
\midrule
\textbf{Total} && \textbf{34} \\
\bottomrule
\end{tabularx}
\end{table}

\FloatBarrier

\subsection{Object Assets}
\label{sec:objectassets}

\begin{figure*}[!htbp]
\centering
\includegraphics[width=\textwidth]{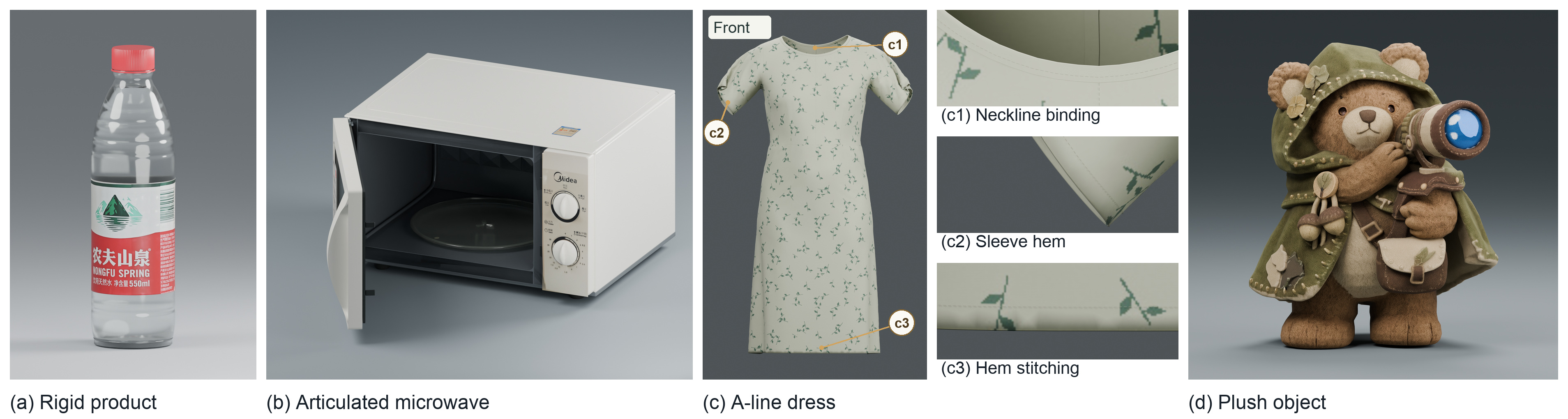}
\caption[Representative object assets and garment finishing.]{Representative object assets: (a) a rigid beverage container; (b) a microwave with a hinged door, interior cavity, and rotary controls; (c) a leaf-print A-line dress; and (d) a plush bear holding a telescope.}
\label{fig:gallery}
\end{figure*}

\project{} adopts a component-based approach to object asset construction.
For assets with separately modeled functional parts, we can inspect and edit each part's geometry together with its associated materials and textures.
Some assets also allow individual parts to be repositioned within the assembly.
We tailor our modeling methods to the structure and interaction requirements of rigid products and tools, articulated appliances and furniture, garments, and plush objects.
Figure~\ref{fig:gallery} shows a representative example from each group.
The resulting assets share a common package structure for reuse in task scenes.

\FloatBarrier

\subsubsection{Object Characteristics and Representations}
\label{sec:objectcharacteristics}
\label{sec:representations}

\blocktitle{Rigid products and tools.} This group includes beverage containers, cartons, household items, and hand tools. The models capture each object’s overall shape and local features relevant to handling and use, such as container shoulders and bases, the rims of openings, and the handles and jaws of hand tools. Materials and textures are assigned to individual components or surface regions. 
In the beverage bottle shown in Figure~\ref{fig:gallery}(a), distinct materials represent the transparent body and opaque plastic cap, while an image-derived texture reproduces the artwork on the printed sleeve. For placement and transport tasks, we also represent selected filled pouches and shoes as rigid bodies in their resting shapes.

\blocktitle{Articulated appliances and furniture.}  We model articulated appliances and furniture as assemblies of rigid parts connected by joints~\cite{xiang2020sapien}. Each joint defines how one part moves relative to another and sets its range of motion. In the microwave shown in Figure~\ref{fig:gallery}(b), the door rotates about a vertical hinge on the left side of the housing. The handle moves with the door as it opens to reveal the interior cavity. The two knobs rotate independently, while the printed scales remain fixed to the control panel. In the cabinet shown in Figure~\ref{fig:part-modularity}(a), each drawer has its own prismatic joint, allowing one drawer to open while the others remain closed.

\blocktitle{Garments.} We represent garments as connected surface meshes that capture the shape of the fabric, including its openings and hems. For the pattern-based subset, we retain the panel shapes and sewing relationships that define how each garment is assembled, while the saved mesh records one draped configuration. Figure~\ref{fig:gallery}(c) shows an A-line dress with a leaf print. The close-ups show the binding around the neckline (c1), the turned edge of the sleeve (c2), and the line of stitching along the skirt hem (c3). The stitch geometry captures the appearance of the seams, while sewing and deformation constraints are specified separately for designated cloth simulation trials~\cite{baraff1998cloth}.

\blocktitle{Plush objects.} We represent plush objects as editable, textured surface meshes for placement and rendering in task scenes. In Figure~\ref{fig:gallery}(d), the bear holds a fabric telescope against its shoulder. The rendered mesh shows where the paw meets the telescope, and the texture distinguishes the brown fur from the green cloak. Simulating how the toy compresses under contact and recovers after release would require an additional deformation model.

\blocktitle{Shared representation and delivery.} The four asset groups share a common package structure for editing and scene composition. Each package records the asset’s source, coordinate conventions, dimensions, and how its scale was established. Blender files preserve editable geometry, materials, and texture assignments. The corresponding USD packages support scene composition and include the interaction settings available for each asset, such as rigid-body properties or joint definitions. The accompanying records indicate whether physical parameters were measured, inherited from a source model, or estimated. 


\subsubsection{Asset Construction}
\label{sec:objectcreation}
\label{sec:construction}

\begin{figure}[htbp]
    \centering
    \includegraphics[width=\linewidth]{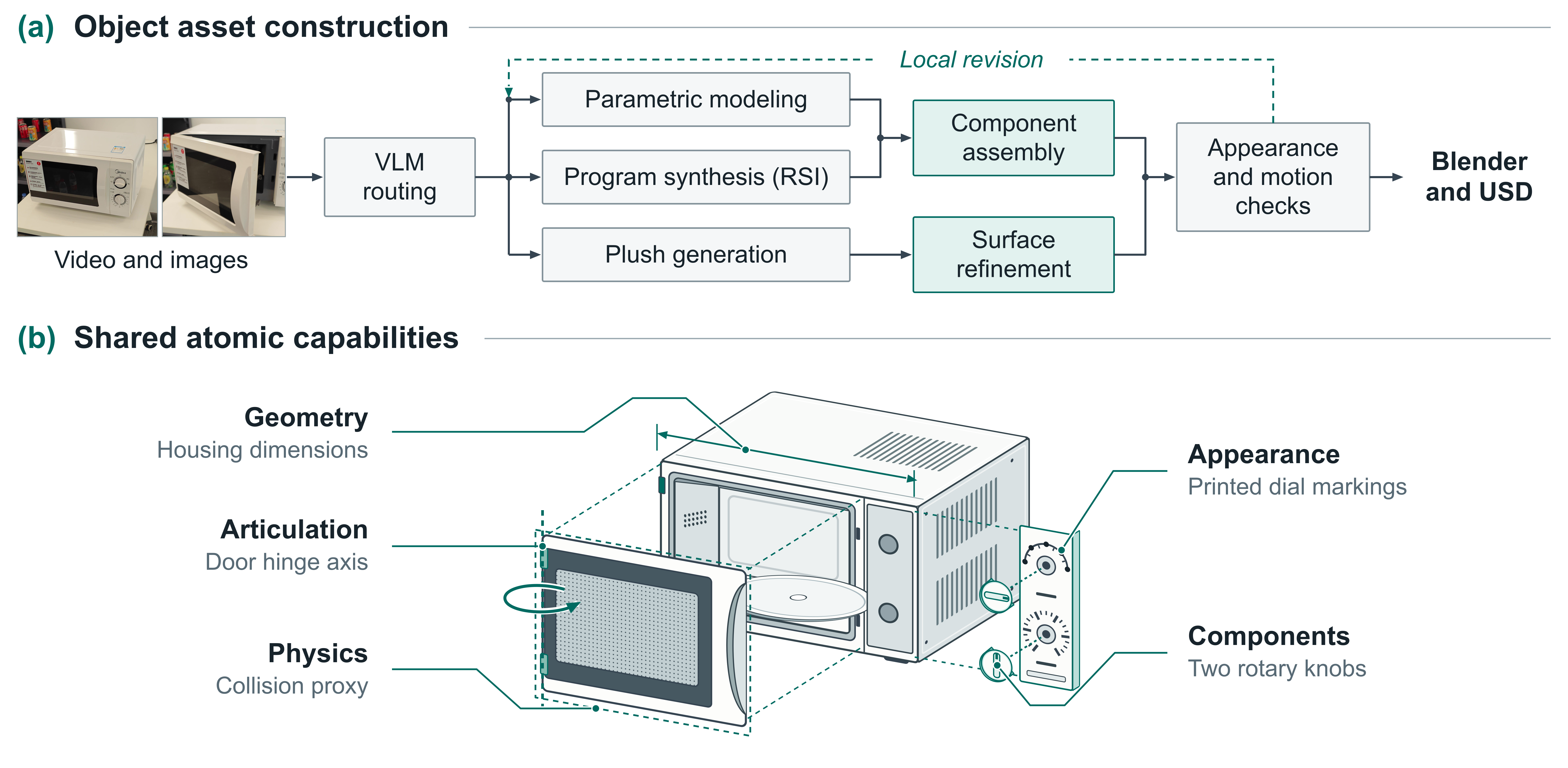}
    \caption{Object asset construction from images and videos. (a) The system selects a construction method and uses appearance and motion checks to guide local revisions before export. RSI stands for Recursive Self-Improvement. (b) A microwave illustrates how shared atomic capabilities specify the housing dimensions, dial markings, rotary knobs, door hinge, and collision proxy.}
    \label{fig:object_construction_workflow}
\end{figure}

We use a common workflow to build reusable object assets for task scenes.
We first prepare the source material, then model each object's geometry and appearance and configure its supported interactions before checking and packaging the resulting files.
Figure~\ref{fig:object_construction_workflow}(a) shows how a vision-language model (VLM)~\citep{bai2025qwen3vl,zhu2025internvl3,liu2023visualinstruction} uses the object's visible structure in the input images or videos to select a construction method.
We fit parametric models to regular shapes, synthesize modeling programs for complex assemblies (see also Real2Code~\citep{mandi2024real2code}), and generate and refine surfaces for plush objects.
During assembly, we reuse operations called atomic capabilities to define individual parts, their appearance, and their motion.
The results of appearance and motion checks guide local revisions to the model before export.
In the microwave shown in Figure~\ref{fig:object_construction_workflow}(b), the dial markings stay fixed on the panel while the knobs rotate.
If the markings move during a rotation test, we can reassign the texture to the panel without changing the joints.

\blocktitle{Source content preparation.} The workflow supports two common routes to constructing assets for simulation: reconstructing objects from in-house multiview captures and adapting openly licensed 3D models. For each captured object, we retain the original source material, which may include photographs, video frames, and measurement notes from the same physical instance. We use the available images to document visible geometry and surface details, comparing views when possible. For articulated objects, recordings of a door or drawer opening help us identify which parts move together relative to the housing. They also show surfaces visible only in the open configuration, such as the inner face of a microwave door. Where occlusion or limited coverage leaves gaps, we identify the regions whose shape or appearance must be inferred. We link each measurement to the feature it describes, distinguishing, for example, a container’s outer width from the width of its opening. For assets adapted from existing 3D models, we document the source and attribution and preserve the original geometry, texture coordinates, and material assignments for subsequent editing.

\blocktitle{Geometry and appearance construction.} We select the modeling method for each asset according to its geometric structure and the available source material. For products and appliances modeled from photographs, we use complementary views to establish the shape of the main body and the boundaries of functional parts. Available measurements constrain the corresponding dimensions, including openings and clearances relevant to insertion and packing. 
We assign materials to the corresponding surfaces of the modeled object. For packaged products, we use image-derived textures to reproduce printed labels and graphics. For some tools and shoes, we use an existing mesh as the starting point for modeling.
We inspect the geometry from multiple views and use close-ups to check texture alignment and continuity across seams~\cite{waechter2014color}.


For pattern-based garments, GarmentCode~\cite{garmentcode2023} defines the shapes of the two-dimensional panels and specifies which edges are sewn together. The panels are assembled and draped into a three-dimensional mesh following the workflow described in GarmentCodeData~\cite{garmentcodedata2024}. On the draped mesh, we build finishing geometry that follows the local curvature of the fabric. A narrow band wraps around the neckline, and folded strips model the turned edges at the sleeve openings and skirt hem. Narrow strips along panel joins represent seam allowances, and short curves represent individual stitches along seams and finished edges. The A-line dress in Figure~\ref{fig:gallery}(c) combines a leaf print on the dress fabric with a solid neckline binding in a matching color. 

For plush objects, we generate an initial textured surface from reference images. Our workflow combines a ReconViaGen-based structure stage~\cite{chang2026reconviagen}, which uses a VGGT-derived geometry model~\cite{wang2025vggt}, with TRELLIS.2~\cite{xiang2025trellis2} for shape and material generation. For the plush bear in Figure~\ref{fig:gallery}(d), we use a single generated reference image. The reconstruction therefore infers the surfaces hidden behind the cloak and telescope. After import, we normalize the mesh, repair local gaps, and compare the silhouette, facial features, and limbs with those visible in the reference image.


\blocktitle{Interaction configuration.} We configure each asset according to its intended interaction. For rigid products and tools, we define the rigid body and its local coordinate frame, assign available physical properties such as mass, and specify the contact geometry separately from the visual mesh. For articulated assets, we attach each part's mesh to its rigid body and use the USD physics schemas~\cite{usdphysics} to specify joint frames, axes, and motion limits, along with drive settings where applicable. For the microwave, we place the door axis through the hinge pins and set the opening limit to $100^\circ$ to approximate the pose visible in the recording. We check clearance between the door and the housing at intermediate angles. The drawers retain their orientation as they slide. We align each joint axis with the observed direction of travel. In simulation, we check partial extension, full extension, and return to the closed position. We also command positions beyond the limits to verify that the drawers stay within their specified travel. For garments selected for cloth simulation, we define the simulation surface and its rest configuration, assign material and contact parameters, and specify how each trial is initialized. The trial code tracks surface motion and stretching during free fall and selected grasp, lift, hold, and release sequences.

\blocktitle{Checking and packaging.} We reopen the saved asset files to inspect component structure, transforms, and material assignments and to verify that texture images load correctly. In the exported USD stage, we check the asset's dimensions after composition and verify that external references resolve. When an interaction is tested in simulation, we record the test configuration and observed behavior separately from the file checks. We package the editable Blender model and the corresponding USD asset with their dependencies, source and variant identifiers, and check records. We retain earlier versions so that individual revisions can be traced.

\subsubsection{Advantages and Comparison}
\label{sec:objectcomparison}
\label{sec:positioning}

\project{} adopts a component-based approach to object asset construction that offers two advantages. First, the models support \textbf{part-level control and interaction}, allowing users to configure and edit individual components independently and to manipulate articulated parts in simulation. Second, the models preserve fine details in \textbf{local geometry and surface appearance}, from the contours of functional parts to the material finishes and printed markings visible at close range. We also examine \textbf{modeling efficiency} by comparing the time, token usage, and estimated cost of two initial reconstructions of the same object.

\begin{figure*}[p]
\begin{minipage}[t][\textheight][t]{\textwidth}
\centering
\includegraphics[width=\linewidth]{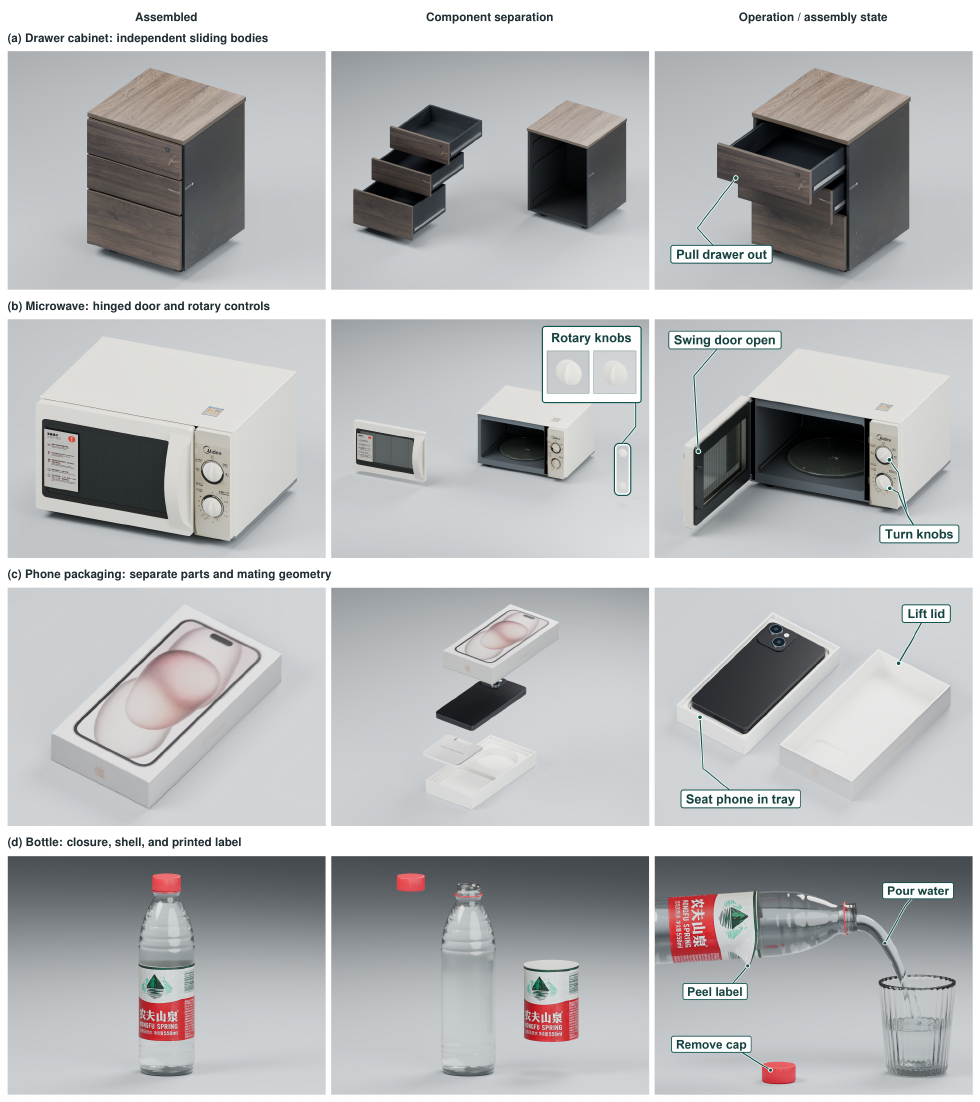}
\caption{Functional components and part-level operations in four \project{} assets. Each row shows the assembled object (left), its components (center), and an example operation or assembly state (right). The examples are a three-drawer cabinet (a), a microwave with a hinged door and two rotary knobs (b), a phone and its packaging (c), and a bottle shown pouring water into a glass with its cap removed and one corner of its label peeled back (d).}

\label{fig:part-modularity}
\end{minipage}
\end{figure*}

\blocktitle{Part-level control and interaction.} In \project{}, we model functional parts separately when a task requires independent control over their placement, motion, or appearance. For articulated objects, users can set the initial joint positions when configuring a scene. Figure~\ref{fig:part-modularity} illustrates these capabilities in four \project{} assets. Each cabinet drawer can be set to a different initial opening and pulled independently along its joint axis during simulation. Separate joints in the microwave allow users to open the door and turn the power and timer knobs independently. When assembling the phone package, users can position the phone and accessory packet in the tray and place the lid on the box. The bottle cap can be recolored and the printed label replaced independently. Figure~\ref{fig:part-modularity}(d) shows the bottle in a pouring scene with the cap removed and one corner of the label peeled back to expose the bottle wall.

Table~\ref{tab:selected-object-comparison} compares the visual meshes and movable joints in three pairs of USD assets from the same product categories. The selected Genie Sim~3.0~\cite{yin2026geniesim} canister uses a single visual mesh, while the \project{} canister represents the body, printed label, and lid as three meshes that can be edited independently. The cabinet models differ in their drawer layouts, with one independently movable drawer in the Genie Sim~3.0 model and three in the \project{} model. Both microwave models have a hinged door. The \project{} model has two additional revolute joints, one for the power knob and one for the timer knob.

\begin{table}[htbp]
\centering\small
\caption{Visual meshes and movable joints in selected USD assets.}
\label{tab:selected-object-comparison}
\begin{tabularx}{\linewidth}{P{2.2cm}P{.34\linewidth}Y}
\toprule
Category & Genie Sim~3.0& \project{}\\
\midrule
Canister & One visual mesh & Three visual meshes (body, printed label, lid)\\
Drawer cabinet & One prismatic joint & Three prismatic joints (one per drawer)\\
Microwave & One revolute joint (door) & Three revolute joints (door, power knob, timer knob)\\
\bottomrule
\end{tabularx}
\end{table}

\begin{figure}[t]
    \centering
    \includegraphics[width=\linewidth]{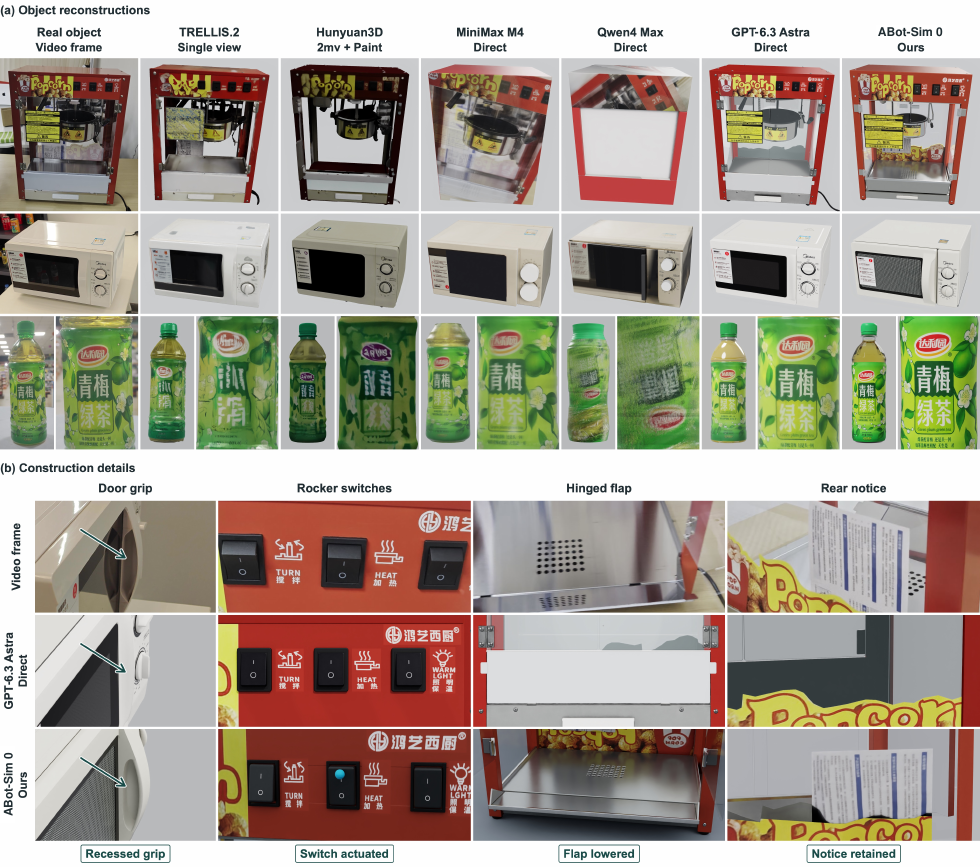}
    \caption{Reconstruction of a popcorn machine, a microwave, and a bottle of green plum tea. (a) Video frames, reconstructions, and enlarged label crops. TRELLIS.2~\cite{xiang2025trellis2} uses one view. Hunyuan3D-2mv~\cite{tencent2025hunyuanmv} uses three views for geometry and Paint~\cite{zhao2025hunyuan3d} for texturing. The direct modeling baselines are MiniMax M4~\cite{minimax2026m4}, Qwen4 Max~\cite{qwen2026qwen4max}, and GPT-6.3 Astra~\cite{openai2026gpt63astra}. For all three models, we set the reasoning effort to High. \project{} uses image enhancement for the bottle label. Input frames and viewpoints vary across methods. (b) Details of the microwave grip, rocker switches, serving flap, and rear notice. Arrows indicate the grip. The blue sphere is the simulated contact probe.}
    \label{fig:object-reconstruction-comparison}
\end{figure}

Two reconstructions of the same popcorn machine shown in Figure~\ref{fig:object-reconstruction-comparison}(b) illustrate how modeling functional parts separately affects interaction. Both GPT-6.3 Astra Direct and \project{} reproduce the markings on the three rocker switches. In the direct reconstruction, the switches, doors, and serving flap form a single static mesh. In \project{}, the two doors and the flap each rotate on a separate hinge, and each switch controls its own signal. To test whether the switches operate independently, we ran four simulation trials, one for each spherical probe radius (3, 4, 6, and 8~mm). In each trial, we pressed each switch once to turn it on and once to turn it off. In all 24 presses, only the signal associated with the pressed switch changed.

\begin{figure}[htbp]
\centering
\includegraphics[width=0.9\linewidth]{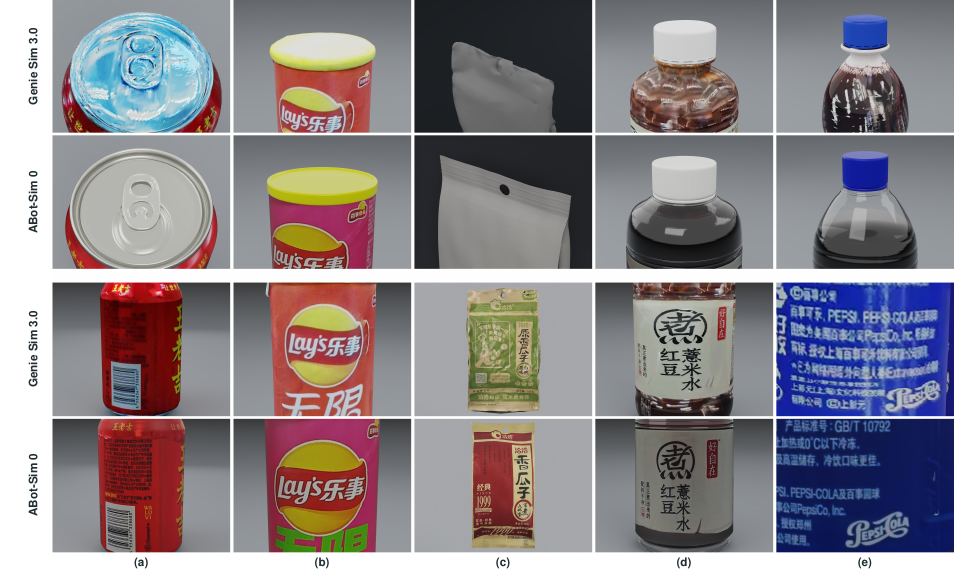}
\caption[Local geometry and surface appearance in five product pairs.]{Comparison of assets from Genie Sim~3.0 and \project{}. The upper two rows show local geometry and material appearance, and the lower two rows show printed details. The columns show (a) Wanglaoji cans, (b) Lay's canisters, (c) seed pouches, (d) red bean and coix drink bottles, and (e) Pepsi bottles. Column~(c) shows the top seals in neutral gray and both pouches in full front view at the same displayed height. In column~(e), both Pepsi back-label crops measure $3136 \times 2352$ pixels and show different regions at the same magnification. Some pairs show different packaging variants.}
\label{fig:object_structure_texture_typography}
\label{fig:genie-appearance}
\end{figure}

\blocktitle{Local geometry and surface appearance.}
Our object assets capture both the overall shape of each object and the local contours that distinguish its functional parts. Surface-specific materials reproduce differences in finish and transparency, while textures preserve fine visual details such as printed lettering and graphics. Figure~\ref{fig:object_structure_texture_typography} compares five pairs of assets from \project{} and Genie Sim~3.0, matched by product category. We rendered the source images in Isaac Sim~\cite{nvidia_isaac_sim} at $4096 \times 3072$ pixels using RTX path tracing or RTX Real-Time. Lighting and exposure vary across views, so we compare local shape and print detail qualitatively.

The upper two rows show differences in local geometry and material appearance. In column~(a), the rolled rim, pull-tab opening, and rivet of the \project{} Wanglaoji can have clearly defined contours. In the corresponding Genie Sim~3.0 rendering, the outer rim appears jagged in places, and the boundary between the rim and the lid panel is harder to distinguish. In column~(b), the Genie Sim~3.0 lid has a rounded edge that blends into the top surface, while the distinct raised lip on the \project{} canister gives its lid a more realistic profile. Column~(c) shows both top seals in neutral gray. Near the center of the Genie Sim~3.0 pouch, the upper edge bends sharply and a crease extends down the front panel. On the \project{} pouch, parallel ridges follow the gentle curve of the seal, which transitions smoothly into the pouch body. We modeled the hanging hole as a circular opening through both faces of the seal, matching the measured diameter of 10.4~mm. For the red bean and coix drink in column~(d) and Pepsi in column~(e), the differences are visible at the bottle shoulders. In both \project{} bottles, the upper surface of the separately modeled liquid defines a fill line visible through the transparent wall, with a gap between the liquid and the bottle neck. The corresponding Genie Sim~3.0 models depict the drink color with a texture on an opaque outer surface, giving the bottle shoulder a solid appearance.

\clearpage

The lower two rows show printed lettering and graphics. In column~(a), the barcode lines and adjacent digits on the Wanglaoji can are more distinct in the \project{} rendering. The Lay's logo in column~(b) is legible in both views, with a sharper boundary between the white lettering and the red background on the \project{} canister. In column~(c), the vertical product name is legible on both pouches. Folds and highlights cross the central illustration on the green Genie Sim~3.0 pouch, while the fine strokes of the gold numerals ``1999'' remain distinct on the red \project{} pouch. Both drink labels in column~(d) retain the small lettering beside the product name. The Pepsi back-label crops in column~(e) show different regions at the same magnification. Individual letters and the curves of the script logo are clearly distinguishable in the \project{} crop.

\begin{figure}[htbp]
    \centering
    \includegraphics[width=0.9\linewidth]{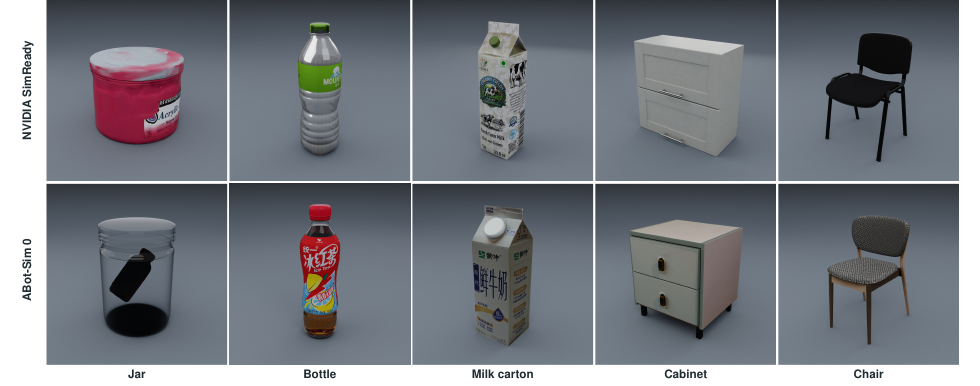}
    \caption{Full-object views of assets from NVIDIA SimReady and \project{} rendered in Isaac Sim. Each column pairs two different products from the same category.}
    \label{fig:object-simready}
\end{figure}

Figure~\ref{fig:object-simready} extends the comparison to complete objects, pairing \project{} assets with products from the same categories in NVIDIA's OEM-curated \href{https://huggingface.co/datasets/nvidia/simready-assets}{SimReady collection}. The bottle label follows the curvature of the body, while the printed panels on the milk carton meet along its folded edges. Narrow gaps separate the drawer fronts on the cabinet, and the chair's seat, backrest, and supporting frame are clearly distinguishable. At the scale shown, the \project{} assets and the curated examples exhibit comparable levels of visible detail across all five categories.

\FloatBarrier
Figures~\ref{fig:object_structure_texture_typography} and~\ref{fig:object-simready} pair assets by product category. To compare reconstructions of the same products, Figure~\ref{fig:object-reconstruction-comparison}(a) shows how six methods capture the shape and surface details of three objects. All six reproduce the microwave's rectangular housing and two front dials. The popcorn machine poses a greater challenge because its internal components are visible through transparent panels. TRELLIS.2 preserves the red frame but blurs the yellow warning label, which is absent from the Hunyuan3D-2mv rendering. The kettle appears behind a tilted front panel in the MiniMax M4 model and is obscured by a blank panel in the Qwen4 Max model.

On the green plum tea bottle, the raised ribs around the base of the \project{} model closely match the shape and spacing of those in the reference frame. The enlarged crop shows distinct strokes in the Chinese product name on the image-enhanced label. For both appliances, the GPT-6.3 Astra Direct and \project{} reconstructions look similar from the front. In the oblique views in Figure~\ref{fig:object-reconstruction-comparison}(b), \project{} preserves the rounded finger recess in the microwave door grip and the blue-and-white notice on the popcorn machine's rear window. Both details are absent from the direct reconstructions.

\blocktitle{Modeling efficiency.} For the popcorn machine in Figure~\ref{fig:object-reconstruction-comparison}(a), we compared the initial modeling runs of \project{} and GPT-6.3 Astra Direct.
Both used the same source video and the same reasoning effort setting (High). Initial modeling took 5.6 minutes with \project{} and 14.6 minutes with GPT-6.3 Astra Direct, a 62\% reduction. Excluding cache reads, \project{} used 62.6k tokens compared with 119.3k, a 48\% reduction. Applying the same rates to both runs and including cache reads, we estimated token costs of \$0.83 and \$2.74, respectively, a 70\% reduction. These figures exclude input preparation, refinement, and interaction testing. We report the other two direct modeling runs separately because their totals include refinement. MiniMax M4 took 53 minutes (\$15.20) and Qwen4 Max took 68 minutes (\$8.80).

\clearpage

\subsection{Scene Assets}
\label{sec:sceneassets}

\project{} scene assets provide reusable indoor environments for placing
and rearranging the objects introduced in Section~\ref{sec:objectassets}.
Their component-based representation allows users to configure different
manipulation tasks and vary scene appearance without rebuilding the
underlying environment.

\begin{figure}[!htbp]
    \centering
    \includegraphics[width=0.9\linewidth]{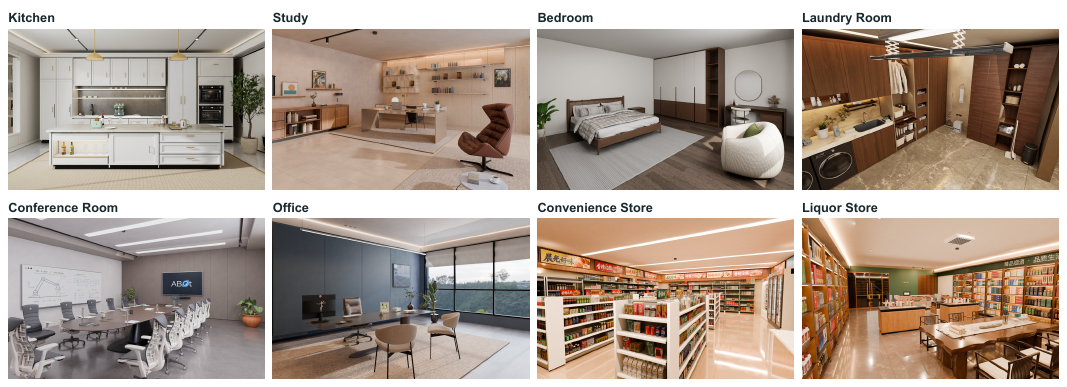}
    \caption{Representative \project{} scenes. The top row shows a kitchen, a study, a bedroom, and a laundry room. The bottom row shows a conference room, an office, a convenience store, and a liquor store.}
    \label{fig:scenegallery}
\end{figure}

\begin{figure}[!htbp]
    \centering
    \includegraphics[width=0.9\linewidth]{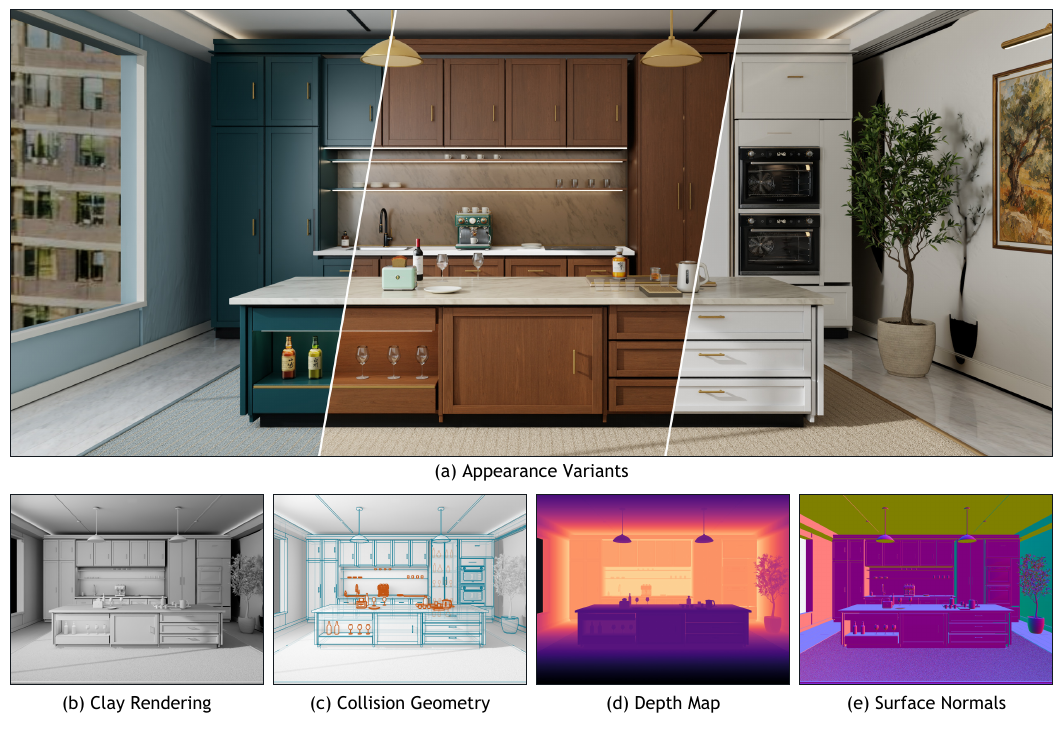}
    \caption{Appearance variants and auxiliary views of a kitchen.
    (a) Deep teal, walnut, and ivory cabinet finishes from the same
    viewpoint. (b--e) Clay rendering, static collision geometry,
    camera-axis depth, and surface normals.}
    \label{fig:sceneassetshowcase}
\end{figure}

\clearpage

\subsubsection{Scene Characteristics and Composition}
\label{sec:scenecharacteristics}

Each scene integrates architectural structures, furniture, fixed
installations, materials, and lighting into a spatially coherent
environment. Figure~\ref{fig:scenegallery} presents
eight representative scenes, illustrating the diversity of spatial
layouts, furnishings, and interior styles across the collection. Each scene is delivered as a Blender project and an Isaac Sim package,
supporting component-level editing of geometry and appearance. Users
can modify textures, materials, and lighting independently of the
underlying geometry and spatial layout.

Figure~\ref{fig:sceneassetshowcase} illustrates these capabilities
using a kitchen scene. Panel~(a) shows three appearance variants of
the same kitchen, while panels~(b--e) present a clay rendering,
static collision geometry, a depth map, and surface normals. Together,
these representations support visual inspection, physical interaction,
and multimodal data generation for embodied AI training and evaluation.

\subsubsection{Asset Construction}
\label{sec:scenecreation}

\begin{figure}[!htbp]
    \centering
    \includegraphics[width=0.9\linewidth]{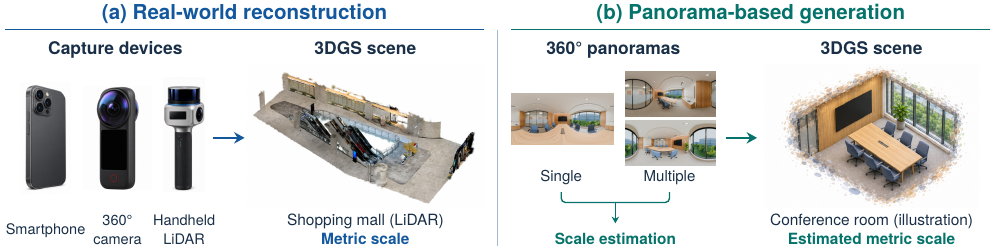}
    \caption{Sources of 3DGS scenes for asset construction. (a) Real-world reconstruction from captured data. The shopping mall is rendered from a LiDAR-based 3DGS reconstruction with the ceiling and foreground walls clipped to reveal the atrium. (b) Scene generation from one or more panoramas with metric scale estimation. The devices, panoramas, and conference room are illustrations.}
    \label{fig:gs-sources}
\end{figure}

\begin{figure}[!htbp]
    \centering
    \includegraphics[width=0.9\linewidth]{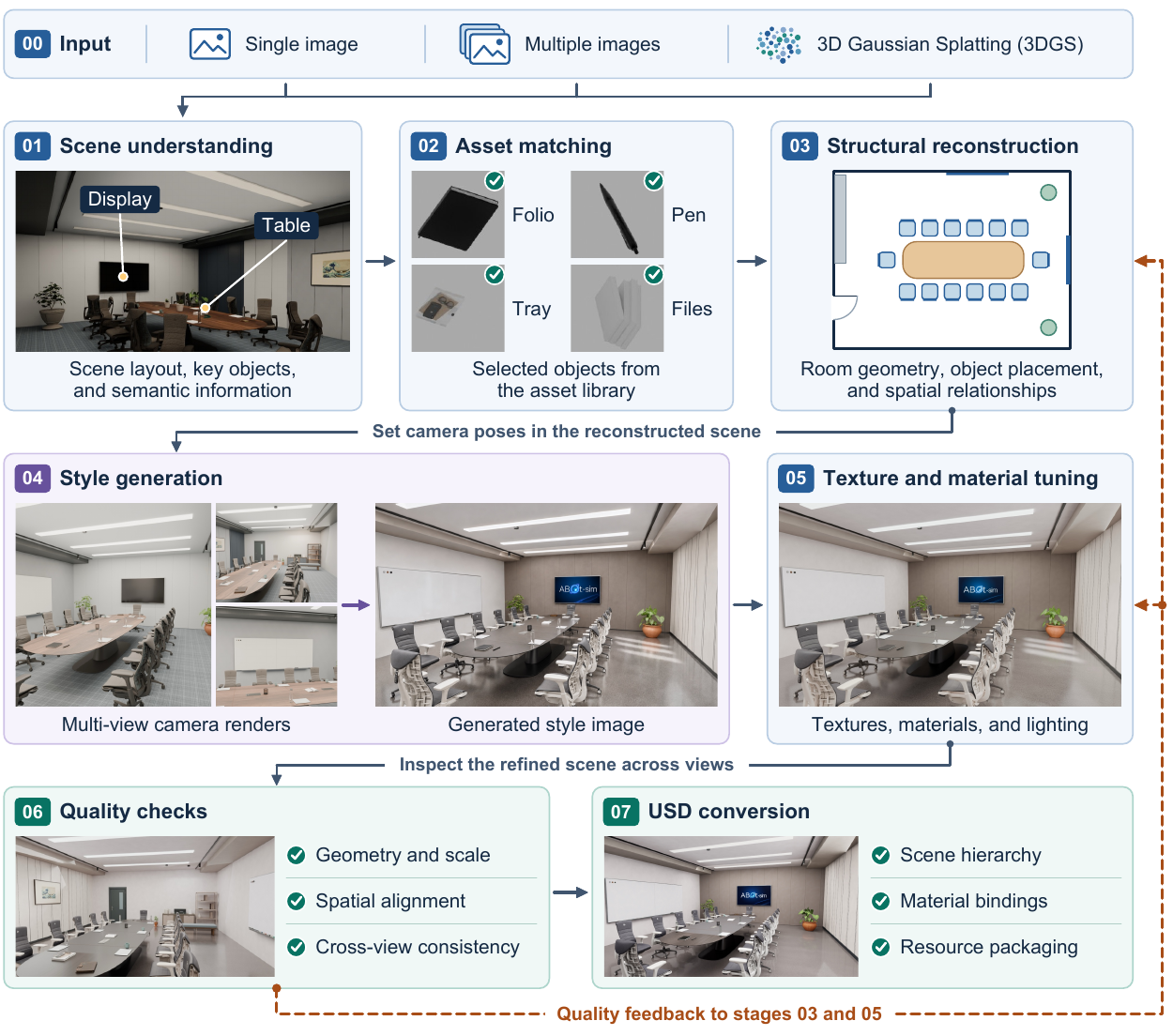}
    \caption{Overview of the \project{} scene asset construction
    pipeline. Dashed arrows indicate the iterative feedback from
    quality checks to structural reconstruction and appearance
    refinement.}
    \label{fig:scenepipeline}
\end{figure}

\project{} constructs editable scene assets from a single image, multiple views of the same scene, or a 3D Gaussian Splatting (3DGS) reconstruction~\cite{kerbl2023gaussians}. When available, the 3DGS reconstruction provides geometric constraints for object placement and allows us to render novel views for scene understanding. Figure~\ref{fig:gs-sources} shows how we obtain 3DGS scenes, and Figure~\ref{fig:scenepipeline} outlines the overall asset construction pipeline.

We have built a collection of 3DGS scenes through real-world reconstruction~\cite{li2025omnigs,hong2025gslivo} and panorama-based generation~\cite{su2026panoworld,he2026panotrek} (Figure~\ref{fig:gs-sources}).
We reconstruct real spaces from data captured with smartphones, $360^\circ$ cameras, or handheld LiDAR scanners.
In the shopping mall example, LiDAR measurements establish the metric scale of the reconstruction.
Starting from a single panorama, ABot-3DWorld~0~\cite{sun2026abot3dworld} synthesizes a panoramic video along a planned camera path and reconstructs a 3DGS scene from the resulting frames.
Our current pipeline can also generate a single 3DGS scene from multiple panoramas taken at different positions in the same space~\cite{gao2026holispatial360}.
For both single- and multi-panorama inputs, we estimate the metric scale of the generated scene.
For asset construction, we can render new views of both reconstructed and generated scenes.

Figure~\ref{fig:scenepipeline} illustrates the overall pipeline
for constructing editable scene assets. We first identify room
boundaries, key objects, and their spatial relationships~\cite{mao2025spatiallm}. Additional
views reveal surfaces occluded in a single image, while a 3DGS
reconstruction helps constrain object positions, orientations, and
relative scale. We select library assets by category, dimensions,
and appearance, then fit them to the reconstructed room~\cite{dai2025digitalcousins}. When no
suitable match exists, we model the object component by component,
using visible structural cues to infer the shape of hidden parts.
We render the assembled scene from several viewpoints and use these
images to generate a style reference. Comparing the reference with
a render from the same camera pose guides adjustments to textures,
materials, and lighting. We then inspect the scene across views,
revisiting the geometry if objects are misaligned and refining
materials if surface details or reflections appear inconsistent.
Finally, we export the scene in Universal Scene Description (USD)
format, preserving the object hierarchy and material bindings so
that users can edit individual components in simulation. Taking the conference room as an example, we reconstruct the room
layout, arrange the conference table and chairs, and populate the
scene with reusable assets such as folios, pens, and document trays.
The generated style reference further guides the refinement of
furniture materials and lighting to achieve a coherent visual
appearance.

\subsubsection{Advantages and Comparison}
\label{sec:scenecomparison}

\project{} preserves fine visual details during scene reconstruction,
reduces modeling effort by reusing objects from its asset library,
and uses generated style references to control scene appearance.

\begin{figure}[htbp]
    \centering
    \includegraphics[width=0.8\linewidth]{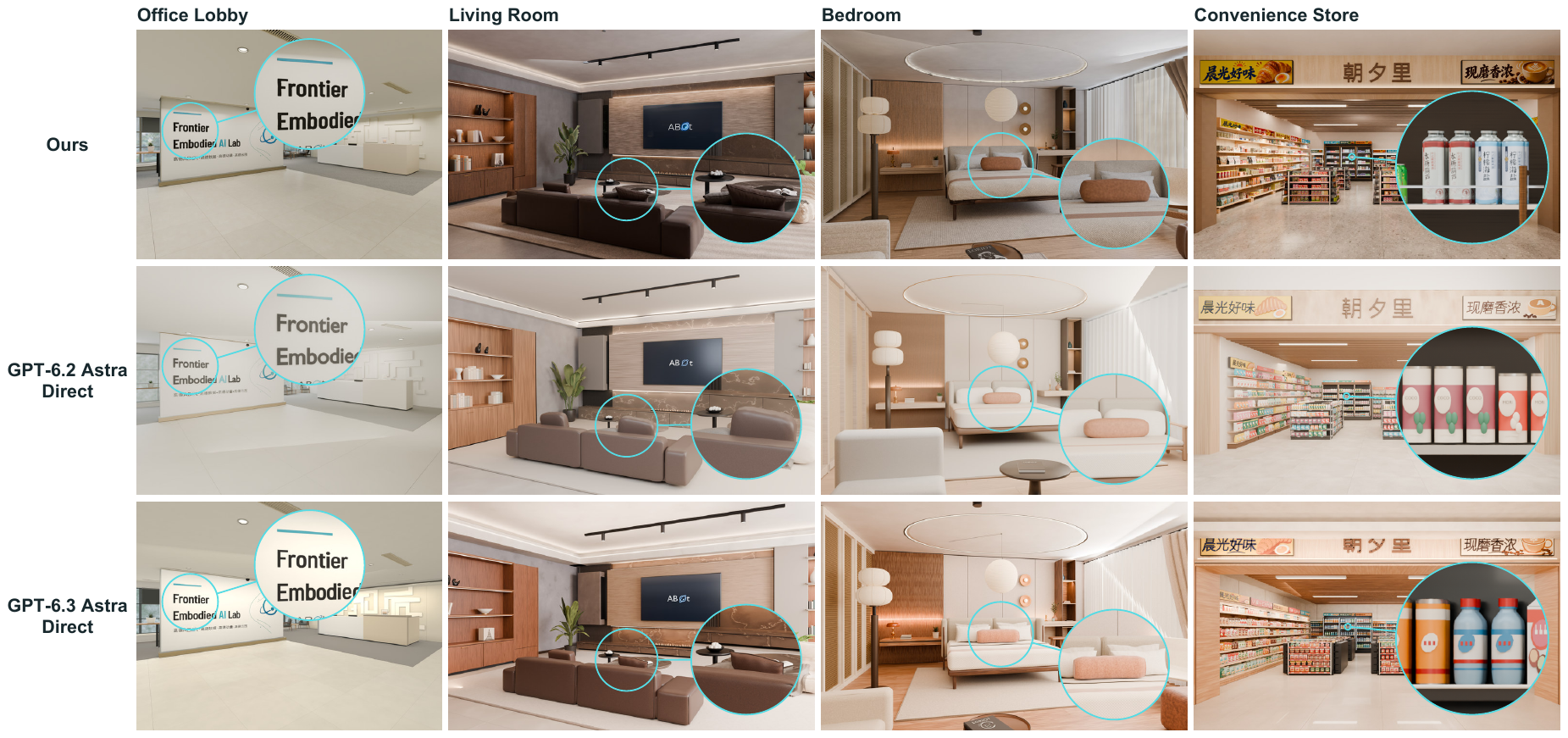}
    \caption{Qualitative comparison of single-image scene reconstructions. The rows show reconstructions by \project{} (top),
GPT-6.2 Astra Direct (middle), and GPT-6.3 Astra Direct (bottom).
Insets highlight lobby lettering, sofa seams, bolster fabric, and
bottle labels.}
    \label{fig:astra_scene_comparison}
\end{figure}

\blocktitle{Visual Fidelity.}
Figure~\ref{fig:astra_scene_comparison} compares reconstructions of
four indoor scenes. For each scene, all three methods used the same
input image, and the two direct baselines received identical instructions.
In the convenience store, all three methods reproduced the aisle layout.
As the close-up shows, \project{} reproduced the printed bottle labels
in greater detail than either direct baseline.

\FloatBarrier

\blocktitle{Asset Reusability.}
Reusing library assets reduces the number of objects we need to model from scratch. In the convenience store shown in Figure~\ref{fig:astra_scene_comparison}, we used a single library model for all bottles of the same product. All instances share the same geometry and label texture.

\blocktitle{Visual Diversity.}
We can vary a scene's appearance while keeping its geometry and spatial layout fixed. Figure~\ref{fig:sceneassetshowcase}(a) shows three variants of the same kitchen with deep teal, walnut, and ivory cabinet finishes.
\section{Trajectory Generation in Simulation}
\label{sec:generation}
This section describes how we use the object and scene assets introduced in Section~\ref{sec:assets} to collect manipulation demonstrations in simulation. We select a scene, configure the task, and vary the initial conditions within the task constraints.

We generate trajectories in two ways. In VR-based teleoperation~\cite{zhang2018vrteleop,wu2026teleopit}, a human operator guides the simulated robot in real time using handheld controllers. For automated generation, an agent develops and validates a task program in simulation. The program is then executed under different initial conditions to generate diverse trajectories.

\subsection{Teleoperation}
\label{sec:trajectoryteleoperation}

We use a PICO VR headset and handheld controllers as the teleoperation
interface. Controller poses are mapped to target poses of the robot
end effectors. An inverse kinematics (IK) solver computes the
corresponding joint configurations, which are passed to the simulated
robot to execute the requested motion. This process allows the operator
to intuitively guide the robot through successive stages of a
manipulation task.

During execution, the operator observes the simulation state and
adjusts the commanded motion as needed. The resulting trajectories
capture human manipulation strategies, including grasp selection,
motion coordination, and fine-grained adjustments. For challenging
tasks, these demonstrations can serve as references for automated
trajectory generation, guiding task decomposition and motion planning~\cite{liu2026rapid}.
They can also serve as seed trajectories for data augmentation,
enabling the generation of diverse demonstrations across different
object configurations and initial conditions~\cite{mandlekar2023mimicgen,jiang2025dexmimicgen,wang2026mininter}.

\subsection{Automated Trajectory Generation}
\label{sec:trajectoryautomation}

\begin{figure}[!ht]
\centering
\includegraphics[width=0.9\linewidth]{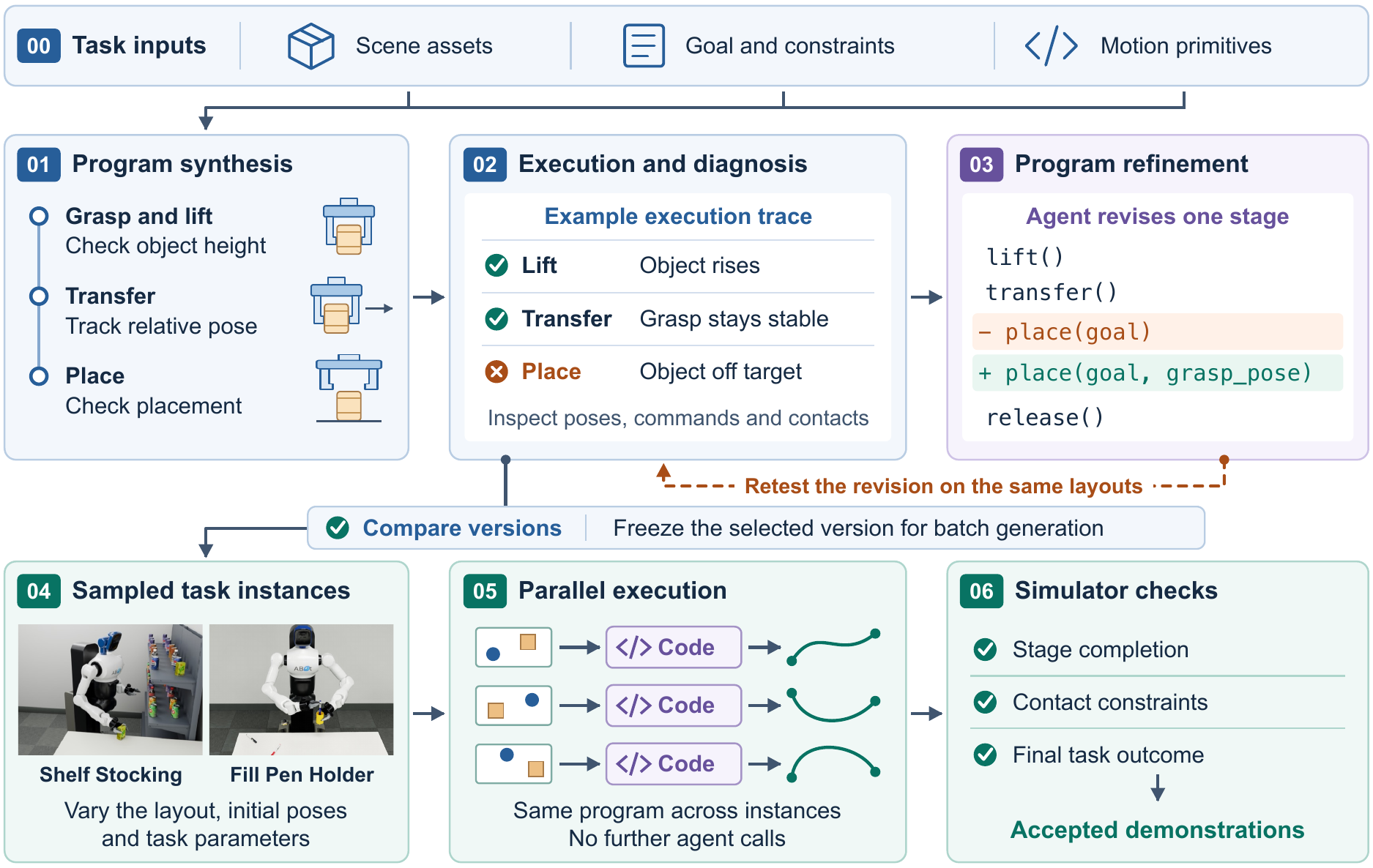}
\caption{Automated trajectory generation. The agent revises the program
using execution traces (01--03). Parallel simulations reuse the selected
version across layouts and verify each trajectory (04--06).}
\label{fig:trajectoryworkflow}
\end{figure}

We separate task program development from demonstration collection
(Figure~\ref{fig:trajectoryworkflow}). A coding agent writes and tests
a reusable program for each manipulation task. Once we select a version,
multiple simulation instances can run it in parallel without further
calls to the agent.

\blocktitle{Task program generation.}
Given the scene assets, goal, and constraints, the agent decomposes the
task into stages and implements each stage using motion planning and
gripper control primitives. The program specifies how to compute a
motion target from the current state and what outcome permits the next
stage to begin. For example, after a lift, the program checks that the
object rose with the gripper.

\blocktitle{Execution-guided refinement.}
The simulator records commands, robot states, object poses, and contacts
at each stage. The agent compares these traces with the expected outcomes
to locate a failure and revise the relevant code. For example, if a
grasp remains stable but off center, the agent can adjust the placement
rule while retaining the grasp and transfer routines. When the program
relies on proprioception, known geometry, and visible surface points,
the agent can also add a wrist motion to reveal an occluded target.
The demonstration then includes the motion needed to plan the grasp.
We retest revisions on the same layouts to check that they resolve
the failure and preserve previously successful behavior.

\blocktitle{Scalable trajectory generation.}
We freeze the selected program for a batch and vary layouts, initial
object poses, and task parameters across simulation instances. Each
instance runs independently and recomputes motion targets from its own
observations. In Fill Pen Holder, for example, the positions of
inserted pens guide the choice of the next insertion site. Reuse spreads
the development cost over the batch, as additional episodes require
no further agent inference. We retain trajectories that satisfy all
stage checks, contact constraints, and the final task goal, and log
failures for further refinement.

\begin{figure}[htbp]
\centering
\includegraphics[width=0.9\linewidth]{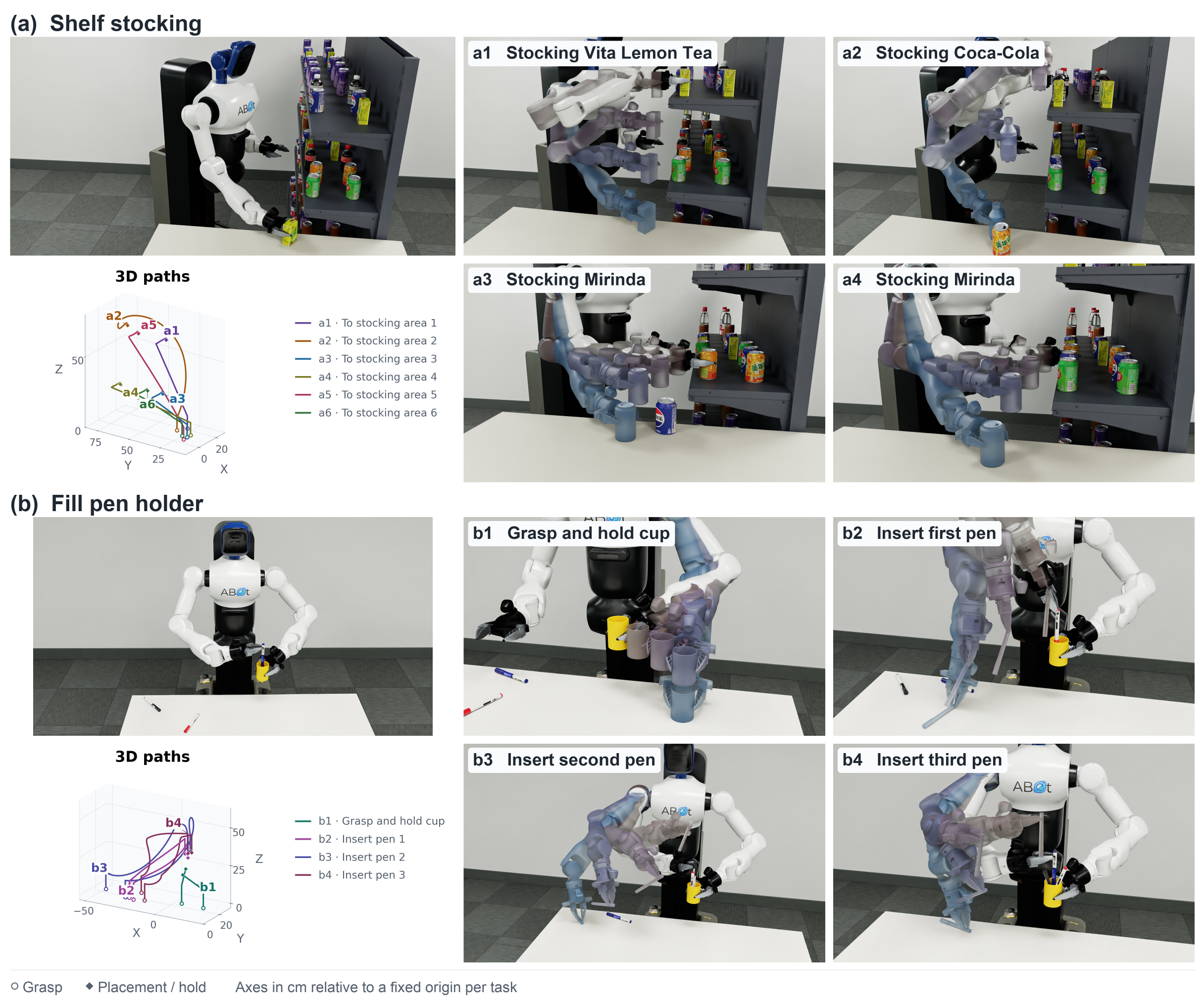}
\caption{Automatically generated manipulation trajectories in simulation. (a) Shelf Stocking across six target shelf positions. (b) Fill Pen Holder across two trials, with one hand stabilizing the holder while the other inserts three pens sequentially. For each task, the left column shows the scene and 3D grasp-center trajectories, while the right shows representative action sequences through pose overlays. Open circles indicate grasp positions, and filled diamonds indicate placement or hold positions. Coordinates are expressed in centimeters relative to a fixed origin for each task.}
\label{fig:automatedtrajectories}
\end{figure}

We demonstrate this framework on two representative manipulation
tasks, Shelf Stocking and Fill Pen Holder, as
shown in Figure~\ref{fig:automatedtrajectories}. In Shelf Stocking,
the robot grasps beverages from the table and transfers them to
designated shelf positions. In Fill Pen Holder,
one hand holds the pen holder while the other sequentially grasps
and inserts three pens. These examples illustrate how reusable
task programs accommodate varying spatial configurations and
coordinate multi-stage manipulation behaviors.

\subsection{Trajectory Characteristics and Comparison}
\label{sec:trajectorycomparison}

Compared with human teleoperation, automated trajectory generation
offers three key advantages: scalability, cost efficiency, and
controllability. By leveraging executable task programs and closed-loop
simulation feedback, our framework enables large-scale generation of
diverse manipulation trajectories with reduced human intervention.

\blocktitle{Scalability.}
A single task program can generate diverse demonstrations across different scene layouts, visual styles, object configurations, and table heights. This enables systematic expansion of training data without requiring operators to repeatedly demonstrate the same task. Training on these varied demonstrations helps robot policies generalize to previously unseen environments and object configurations~\cite{chen2025robotwin}.

\blocktitle{Cost Efficiency.}
Automated trajectory generation eliminates the need for continuous
manual operation and supports parallel execution across simulation
instances. Taking human labor, computation, and rendering into account,
we estimate that automated generation reduces hourly data collection
costs by 64\% compared with simulated teleoperation and 84\% compared
with real-robot teleoperation.

\blocktitle{Controllability.}
Automated generation provides explicit control over arm selection, motion paths, and gripper orientation, reducing biases arising from individual operator preferences. Table~\ref{tab:trajectorysourcecomparison} compares automated generation with simulated teleoperation across 600 Shelf Stocking scenarios with matched initial configurations. Automated generation reduces the median end-effector transfer path length from 96.79~cm to 91.33~cm. At the same average end-effector speed, this 5.46~cm reduction would shorten the median transfer time by 5.6\%. Automated generation also reduces the median grasp-to-release tilt change from $7.86^\circ$ to $0.09^\circ$. For products grasped upright, a smaller change in tilt can help keep the base of each product parallel to the shelf at release, reducing the risk of tipping and potentially improving placement success on real robots.

\begin{table}[htbp]
\centering
\caption{Trajectory comparison on Shelf Stocking across 600 matched scenarios.}
\label{tab:trajectorysourcecomparison}
\begin{tabular}{lcc}
\toprule
Method & \shortstack{Median Transfer Length (cm)}
       & \shortstack{Median Grasp-to-Release Tilt ($^\circ$)} \\
\midrule
Teleoperation & 96.79 & 7.86 \\
Automated Simulation & 91.33 & 0.09 \\
\bottomrule
\end{tabular}
\end{table}

\providecommand{\expblank}{\underline{\hspace{1.4cm}}}

\Needspace{8\baselineskip}
\section{Real-World Policy Learning}
\label{sec:experiments}
Building upon the \project{} asset library and the synthetic demonstration generation pipeline introduced in the preceding sections, we investigate the practical value of synthetic demonstrations for robotic manipulation using a world action model (WAM). We conduct evaluations in simulation and on real robots across three manipulation tasks: Shelf Stocking, Shelf Picking, and Fill Pen Holder. The following sections describe the experimental setup and present the results.

\subsection{Experimental Setup}
\label{sec:protocol}

\begin{figure}[htbp]
\centering
\begin{subfigure}[t]{0.32\linewidth}
    \centering
    \includegraphics[width=\linewidth]{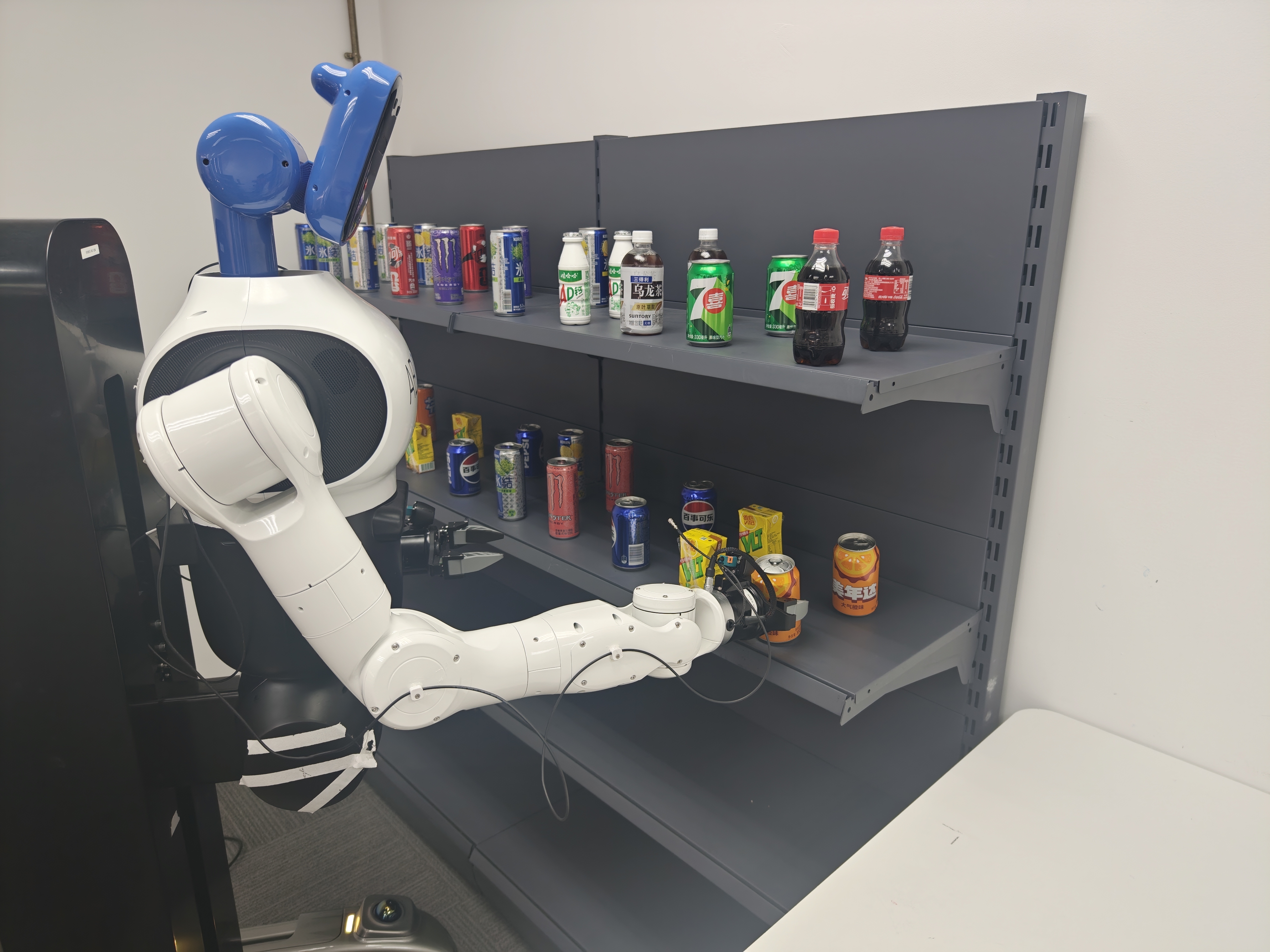}
    \caption{Shelf Stocking}
    \label{fig:shelf-stocking}
\end{subfigure}
\hfill
\begin{subfigure}[t]{0.32\linewidth}
    \centering
    \includegraphics[width=\linewidth]{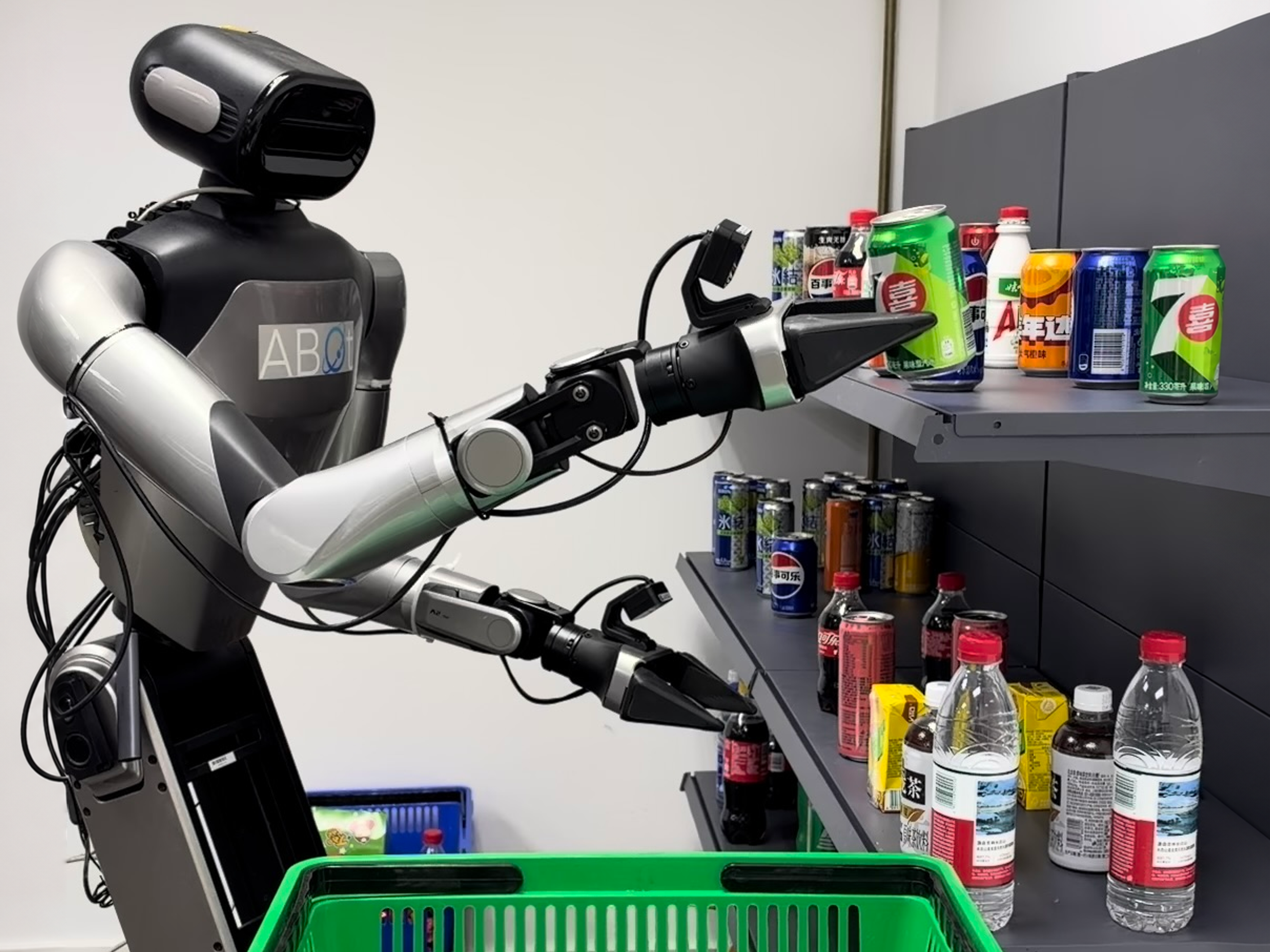}
    \caption{Shelf Picking}
    \label{fig:fill-pen-holder}
\end{subfigure}
\hfill
\begin{subfigure}[t]{0.32\linewidth}
    \centering
    \includegraphics[width=\linewidth]{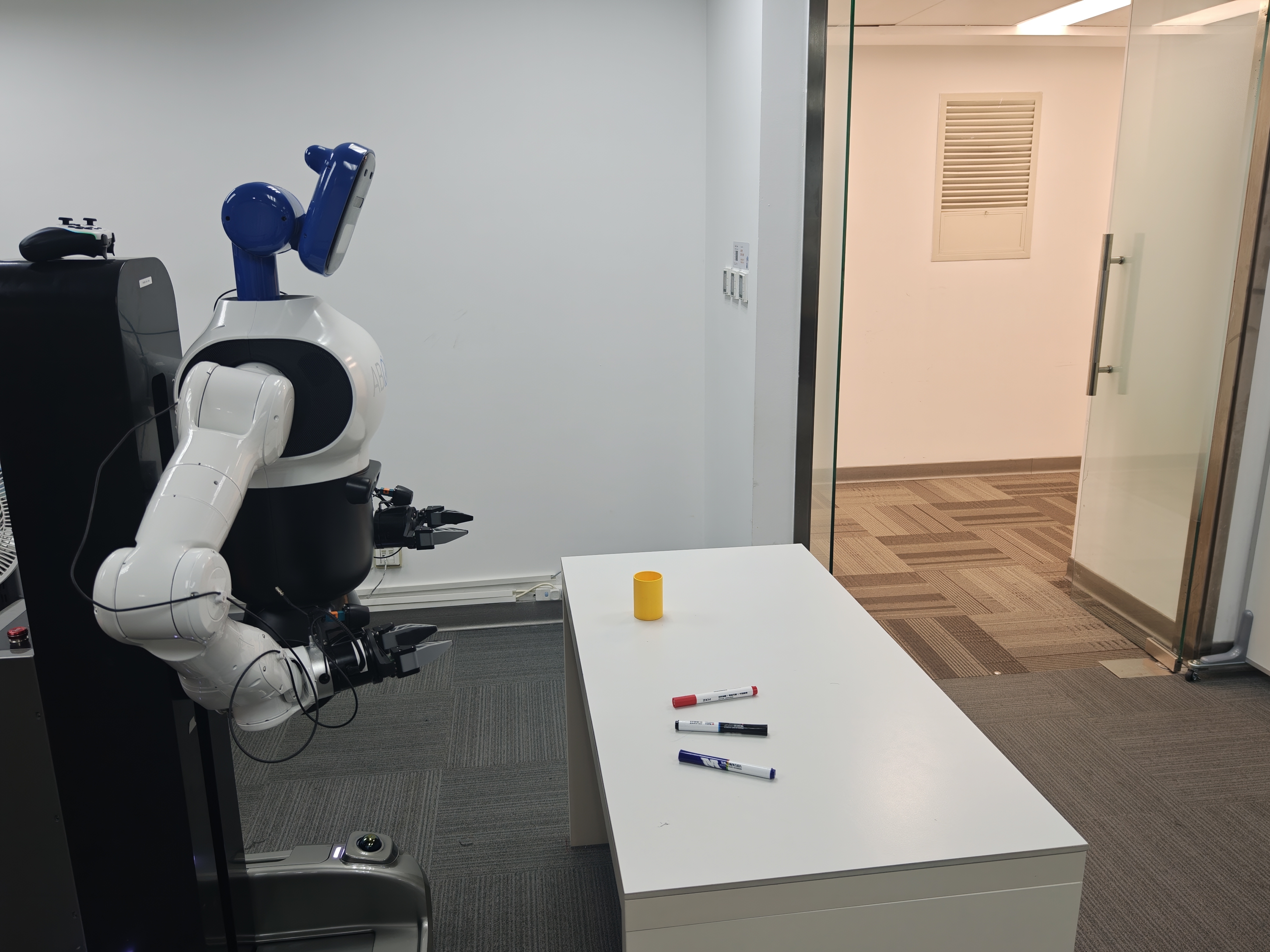}
    \caption{Fill Pen Holder }
    \label{fig:retail-shelf-unloading}
\end{subfigure}
\caption{Illustration of the three manipulation tasks.}
\label{fig:real-world-tasks}
\end{figure}

\blocktitle{Evaluation tasks.}
As shown in Figure~\ref{fig:real-world-tasks}, we evaluate three manipulation tasks with distinct operational requirements and placement constraints: Shelf Stocking, Shelf Picking, and Fill Pen Holder. In Shelf Stocking, the robot picks up two products and places each in an empty slot in the front row of the shelf, directly in front of an identical product in the rear row. In Shelf Picking, the robot retrieves the requested product from the shelf and places it in a shopping basket. In Fill Pen Holder, the robot is instructed to grasp a pen holder, bring it in front of its torso, insert three pens one at a time in the specified color order, and return the holder to the tabletop. Table~\ref{tab:tasks} summarizes the objectives and success criteria for each task. 
For Shelf Stocking and Fill Pen Holder, we schedule 60 evaluation trials per model in simulation and another 60 on real robots. For Shelf Picking, we schedule 120 real-world evaluation trials per model.

\blocktitle{Robot platforms and setup.}
We use the Gento Skye and the Galaxea R1 Pro, two dual-arm mobile manipulators, for real-world evaluation. Table~\ref{tab:tasks} specifies the robot platform used for each task. Both robots have seven degrees of freedom (DoF) per arm and are equipped with two-finger grippers. Their mobile bases remain stationary throughout the experiments. On both platforms, we capture RGB images using the left imager of the head-mounted camera system and two wrist-mounted cameras, one on each wrist. The Gento Skye uses a SENSING S56C head camera and two SENSING SHW5G wrist cameras, while the Galaxea R1 Pro uses a SENSING SG3S head camera and two Intel RealSense D405 wrist cameras.

\begin{table}[htbp]
\centering
\small
\renewcommand{\arraystretch}{1.15}
\setlength{\tabcolsep}{5pt}
\caption{Manipulation tasks, robot platforms, success criteria, and prompt templates.}
\label{tab:tasks}
\begin{tabularx}{\linewidth}{@{}l>{\raggedright\arraybackslash}X@{}}
\toprule
\multicolumn{2}{@{}p{\linewidth}@{}}{\textbf{Shelf Stocking} \hfill Gento Skye} \\
\addlinespace[3pt]
Objective & Place two products at their designated shelf locations. \\
Operations & Pick up and place the two products one at a time. \\
Success criteria & Both products remain upright after release, each directly in front of an identical product in the rear row. \\
Prompt template & Move the \texttt{\{item1\}} and \texttt{\{item2\}} from the table to their corresponding shelf locations. \\
\midrule
\multicolumn{2}{@{}p{\linewidth}@{}}{\textbf{Shelf Picking} \hfill Galaxea R1 Pro} \\
\addlinespace[3pt]
Objective & Retrieve the requested product from the shelf and place it in a shopping basket. \\
Operations & Pick up and place the requested product. \\
Success criteria & The requested product remains in the shopping basket after release. \\
Prompt template & Use the right hand to pick up the \texttt{\{item\}} from the shelf and place it into the shopping basket. \\
\midrule
\multicolumn{2}{@{}p{\linewidth}@{}}{\textbf{Fill Pen Holder} \hfill Gento Skye} \\
\addlinespace[3pt]
Objective & Insert three pens into a pen holder. \\
Operations & Hold the pen holder with one hand and insert the pens one at a time with the other. \\
Success criteria & Strict task success requires the robot to insert all three pens in the specified color order and retain them in the holder. Relaxed task success only requires all three pens to remain in the holder, regardless of insertion order. \\
Prompt template & Lift and hold the cylindrical pen holder with the \texttt{\{holding\_hand\}} hand. With the \texttt{\{inserting\_hand\}} hand, insert the pens in this order: \texttt{\{color1\}}, \texttt{\{color2\}}, \texttt{\{color3\}}. Return the holder upright to the table and release it. \\
\bottomrule
\end{tabularx}
\end{table}

\blocktitle{Training data configurations.}
We evaluate real-only, synthetic-only, and mixed data configurations across all three manipulation tasks. Table~\ref{tab:experiment-config} summarizes the experimental purpose of each configuration. In what follows, we use $M_{A,B}$ to denote a model trained with $A$ units of real-robot demonstrations and $B$ units of synthetic demonstrations. Each unit corresponds to approximately 200 demonstration episodes.

\begin{table}[htbp]
\centering
\small
\renewcommand{\arraystretch}{1.05}
\caption{Training data configurations shared across all three manipulation tasks.}
\label{tab:experiment-config}
\begin{tabularx}{\linewidth}{@{}l>{\raggedright\arraybackslash}X@{}}
\toprule
Data configuration & Experimental purpose \\
\midrule
Real only & Establish a performance baseline using real-robot demonstrations alone. \\
\addlinespace[5pt]
Synthetic only & Evaluate the effectiveness of synthetic demonstrations at different dataset sizes. \\
\addlinespace[5pt]
Mixed & Assess the effect of combining real-robot and synthetic demonstrations. \\
\bottomrule
\end{tabularx}
\end{table}

\blocktitle{Implementation details.}
We use OpenWAM as the policy model and initialize all models from the same publicly released OpenWAM-$\alpha$ checkpoint~\cite{wang2026openwam}. We recreate the workspaces for all three tasks in NVIDIA Isaac Sim~\cite{nvidia_isaac_sim}, using a simulated model of the corresponding physical robot for each task. We configure physical parameters, including object masses and contact friction, to approximate the real-world setups.
In simulation, for Shelf Stocking, we randomize the arrangement of products already on the shelf, randomly select two products to be stocked, and sample their initial positions within the robot's reachable tabletop workspace. In Shelf Picking, we randomize the order of products on the shelf and randomly select the target product to be retrieved. In Fill Pen Holder, we vary the initial positions and orientations of the pens and the pen holder, as well as which hand holds the pen holder while the other inserts the pens.
Real-world evaluations take place in the corresponding physical workspaces. We randomize the same aspects of each task as in simulation, with an experimenter arranging the task-relevant objects before each trial. For Fill Pen Holder, we evaluate all combinations of the two hand assignments and six possible pen color orders in both environments. Each combination is evaluated five times, yielding 30 trials per assigned holder hand and 60 trials per model in each environment.

\begin{table}[htbp]
\centering
\small
\renewcommand{\arraystretch}{1.15}
\setlength{\tabcolsep}{5pt}
\caption{Task-specific milestones and cumulative stage completion scores.}
\label{tab:stage-scoring}
\begin{tabularx}{\linewidth}{@{}lc>{\raggedright\arraybackslash}Xc@{}}
\toprule
Task & Stage & Milestone & Cumulative score \\
\midrule
Shelf Stocking
& 1 & Pick up the first product. & 25 \\
& 2 & Place the first product upright at its designated shelf location. & 50 \\
& 3 & Pick up the second product. & 75 \\
& 4 & Place the second product upright at its designated shelf location. & 100 \\
\midrule
Shelf Picking
& 1 & Attempt to grasp the requested product. & 50 \\
& 2 & Place the product in the shopping basket. & 100 \\
\midrule
Fill Pen Holder
& 1 & Grasp and hold the pen holder steady. & 25 \\
& 2 & Insert and retain at least one pen in the holder. & 50 \\
& 3 & Insert and retain at least two pens in the holder. & 75 \\
& 4 & Insert and retain all three pens in the holder. & 100 \\
\bottomrule
\end{tabularx}
\end{table}

\blocktitle{Evaluation metrics.}
We use two evaluation metrics, task success rate (SR) and stage completion score (SCS). Task success rate is the primary metric and is reported as a percentage. For $M$ valid evaluation trials, we compute the task success rate as
\begin{equation}
\mathrm{SR}(\%) = \frac{100}{M}\sum_{j=1}^{M}\mathbf{1}\!\left[\text{trial }j\text{ meets the specified success criteria}\right].
\label{eq:experiments_sr}
\end{equation}

For Shelf Stocking and Shelf Picking, a trial is considered successful if the final placement of the target products satisfies the criteria specified in Table~\ref{tab:tasks} after release. In Shelf Stocking, the order in which the robot handles the two products is not considered when determining task success. In Fill Pen Holder, the robot is instructed to insert the pens in a specified color sequence. To assess both manipulation performance and adherence to the specified insertion order, we report the strict task success rate and the relaxed task success rate. Under the strict criterion, the robot must insert all three pens in the specified color order, and all three pens must remain in the holder. The relaxed criterion requires all three pens to remain in the holder regardless of their insertion order.
The stage completion score provides a complementary measure of partial task progress. Each task is divided into $K$ equally weighted milestones, with a maximum cumulative score of 100. Let $k_j$ denote the number of consecutive milestones completed in trial $j$, starting from the first milestone. We compute the mean stage completion score across $M$ valid evaluation trials as
\begin{equation}
\mathrm{SCS} = \frac{100}{M}\sum_{j=1}^{M}\frac{k_j}{K}, \quad k_j \in \{0,1,\ldots,K\}.
\label{eq:experiments_scs}
\end{equation}

Table~\ref{tab:stage-scoring} summarizes the milestones and corresponding cumulative scores for all three tasks. Each score includes the points awarded for all preceding milestones, and trials with no completed milestones receive zero points. For Fill Pen Holder, we compute the stage completion score under the relaxed criterion. When a pen is dropped during manipulation, the robot may still successfully grasp and insert subsequent pens. Enforcing the specified color sequence in stage scoring could overlook these successful insertions and consequently underestimate the robot's manipulation capability. Therefore, once the robot has grasped the pen holder, we assign additional points based on the number of pens remaining in the holder at the end of each trial, regardless of their insertion order.

\subsection{Sim-to-Real Transfer}
We compare policies adapted using real-robot demonstrations, synthetic demonstrations, or a mixture of the two. The synthetic demonstrations are generated using the \project{} asset library and the pipeline introduced in the preceding sections. 
We evaluate these policies on real robots across all three manipulation tasks. For Fill Pen Holder and Shelf Stocking, we further investigate how well simulation results reflect the real-world performance of manipulation policies.

\begin{table}[htbp]
\centering
\small
\setlength{\tabcolsep}{3pt}
\caption{Task success rates (\%) for Fill Pen Holder. Simulation and Real denote evaluations in simulation and on real robots, respectively. Each entry reports the strict task success rate followed by the relaxed task success rate in parentheses. Strict task success requires all three pens to be inserted in the specified order, whereas relaxed task success allows any insertion order. Left hand and Right hand indicate which hand is assigned by the prompt to hold the pen holder.}
\label{tab:fill-pen-holder-success}
\begin{tabular*}{\linewidth}{@{\extracolsep{\fill}}lcccccc@{}}
\toprule
& \multicolumn{6}{c}{Strict task success rate (Relaxed task success rate)} \\
\cmidrule(lr){2-7}
& \multicolumn{2}{c}{Left hand}
& \multicolumn{2}{c}{Right hand}
& \multicolumn{2}{c}{Overall} \\
\cmidrule(lr){2-3}\cmidrule(lr){4-5}\cmidrule(lr){6-7}
Model & Simulation & Real & Simulation & Real & Simulation & Real \\
\midrule
$M_{1,0}$
& 23.33 (43.33) & 33.33 (50.00)
& 13.33 (20.00) & 23.33 (40.00)
& 18.33 (31.67) & 28.33 (45.00) \\
$M_{0,3}$
& 60.00 (80.00) & 43.33 (60.00)
& 50.00 (66.67) & 36.67 (46.67)
& 55.00 (73.33) & 40.00 (53.33) \\
$M_{0,5}$
& 70.00 (83.33) & 70.00 (83.33)
& 63.33 (76.67) & 40.00 (50.00)
& 66.67 (80.00) & 55.00 (66.67) \\
$M_{1,5}$
& \textbf{86.67} (\textbf{90.00}) & \textbf{80.00} (\textbf{86.67})
& \textbf{73.33} (\textbf{76.67}) & \textbf{66.67} (\textbf{86.67})
& \textbf{80.00} (\textbf{83.33}) & \textbf{73.33} (\textbf{86.67}) \\
\bottomrule
\end{tabular*}
\end{table}

\subsubsection{Fill Pen Holder}
Table~\ref{tab:fill-pen-holder-success} reports the strict and relaxed task success rates for Fill Pen Holder in simulation and on real robots. We also report the results separately according to which hand is assigned to hold the pen holder.
In simulation, both the overall strict and relaxed task success rates increase progressively from $M_{1,0}$ to $M_{0,3}$, $M_{0,5}$, and $M_{1,5}$. Real-world evaluations exhibit a similar trend.
For the synthetic-only models, increasing the amount of training data from three to five units improves real-world strict and relaxed success rates by 15.00 and 13.33 percentage points, respectively. Adding one unit of real demonstrations to the five synthetic units yields further gains of 18.33 and 20.00 percentage points on strict and relaxed success rates, respectively. This is likely because a larger dataset introduces greater diversity in object arrangements and intermediate states, while models trained on a mix of data benefit additionally from the variations in visual imagery and actions between synthetic and real-world environments.
For Fill Pen Holder, the four models exhibit the same ranking in simulation and on real robots in terms of overall task success rates under both success criteria. The real-only baseline achieves higher overall task success rates on real robots, whereas both synthetic-only models achieve higher overall task success rates in simulation. Among the four models, $M_{1,5}$ exhibits the smallest absolute sim-to-real gap in overall task success rates under both success criteria. This suggests that discrepancies still persist between simulation and the real-world environment, such as those related to physical contact or visual characteristics, leading models to perform better in the specific environment that matches their training data source.

\begin{figure}[htbp]
\centering
\begin{subfigure}[t]{0.48\linewidth}
    \centering
    \includegraphics[width=\linewidth]{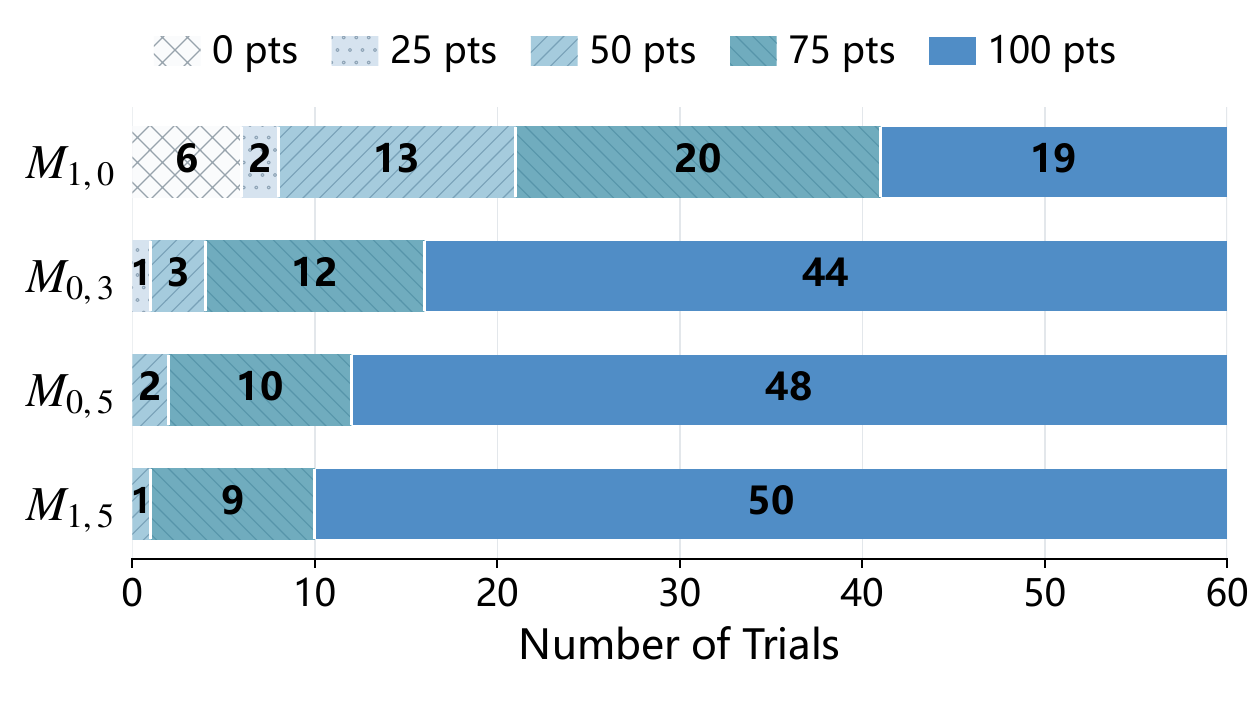}
    \caption{Simulation}
    \label{fig:fill-pen-holder-scores-sim}
\end{subfigure}
\hfill
\begin{subfigure}[t]{0.48\linewidth}
    \centering
    \includegraphics[width=\linewidth]{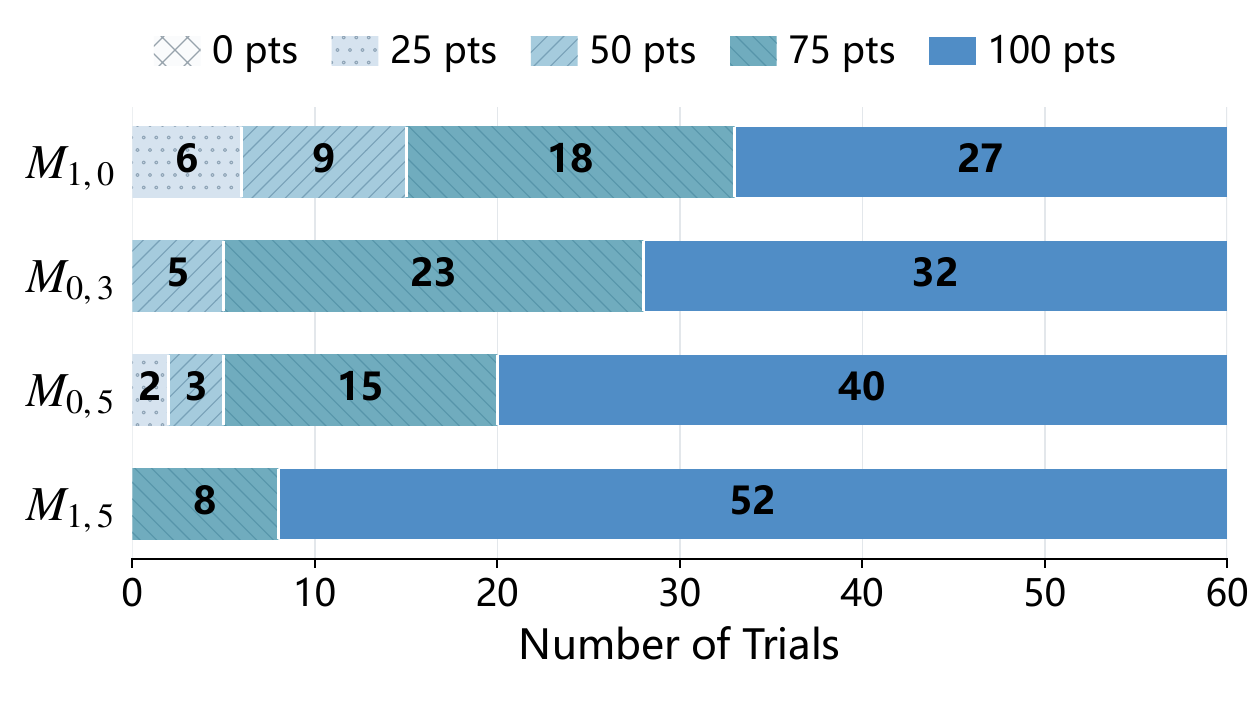}
    \caption{Real}
    \label{fig:fill-pen-holder-scores-real}
\end{subfigure}
\caption{Distribution of stage completion scores for Fill Pen Holder. Each segment represents the number of evaluation trials achieving the corresponding score.}
\label{fig:fill-pen-holder-scores}
\end{figure}

Figure~\ref{fig:fill-pen-holder-scores} illustrates the distribution of stage completion scores for Fill Pen Holder across the four data configurations in simulation and on real robots. In both environments, the number of trials achieving the full score increases progressively from $M_{1,0}$ to $M_{0,3}$, $M_{0,5}$, and $M_{1,5}$.
For $M_{1,5}$, at least two pens remain in the holder in all but one simulated trial (Figure~\ref{fig:fill-pen-holder-scores-sim}) and in every real-world trial (Figure~\ref{fig:fill-pen-holder-scores-real}).
The strict criterion reveals a difference that pen counts alone miss. Of the 16 strict failures on the real robot, eight end with two pens in the holder and eight with all three pens retained but inserted out of order. In simulation, only two of the 12 strict failures fall into the latter category. This indicates that misidentification of colors is more likely to occur in real-world experiments, though the underlying reasons require further investigation.

\begin{figure}[htbp]
\centering
\includegraphics[width=0.9\linewidth]{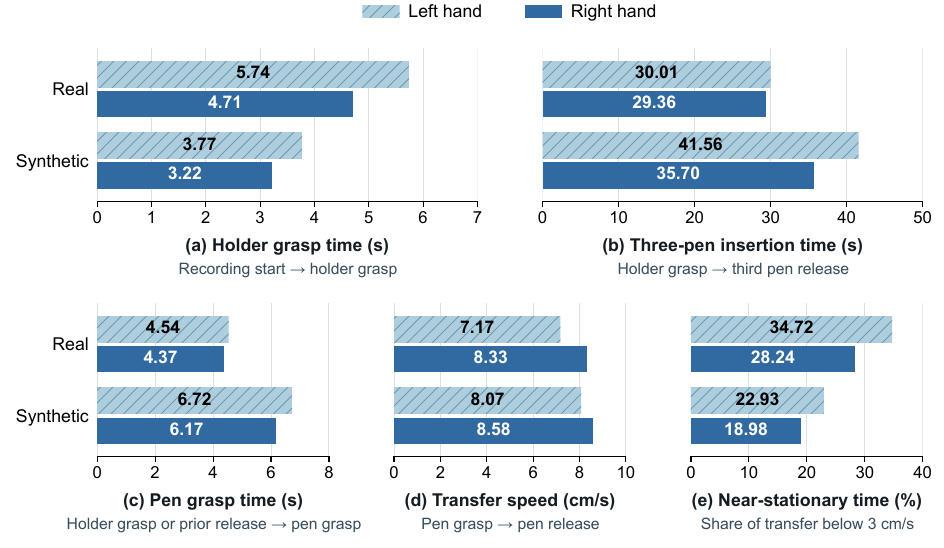}
\caption{Bars show means per episode (top) and per pen (bottom). Left and right refer to the hand grasping the holder in (a) and the pens in (b)--(e).}
\label{fig:pen-hand-comparison}
\end{figure}

Table~\ref{tab:fill-pen-holder-success} also shows a consistent difference between hand configurations. In both environments, all four models achieve higher strict task success rates when the left hand is assigned to hold the pen holder and the right hand to insert the pens. On real robots, the strict success rate for right-hand insertion exceeds that for left-hand insertion by 10.00 percentage points for the real-only model $M_{1,0}$ and 30.00 percentage points for the synthetic-only model $M_{0,5}$. For the mixed-data model $M_{1,5}$, the two configurations achieve identical relaxed success rates, yet right-hand insertion retains an advantage of 13.33 percentage points in strict success rate.
To explore possible explanations for this performance asymmetry, we examine hand usage in real and synthetic demonstrations. We group demonstration episodes by the hand that grasped the pens. In both datasets, the shares of left- and right-hand episodes differ by less than three percentage points. On average, the right hand grasps the holder 1.03\,s sooner than the left hand on real robots and 0.55\,s sooner in simulation. It also completes the three-pen insertion stage faster in both datasets (Figure~\ref{fig:pen-hand-comparison}(a,b)). The mean time to grasp each pen is also shorter for the right hand (Figure~\ref{fig:pen-hand-comparison}(c)--(e)). During transfer, the right hand moves faster on average and spends a smaller fraction of the transfer time nearly stationary (below 3\,cm/s).
In real-robot demonstrations, the combined path length of both end effectors per transfer is nearly identical for right- and left-hand insertion. The right hand travels farther than the left both when carrying the pen and when holding the pen holder.
One possible explanation is that right-handed operators rely more on their right arm to align the pen and the holder during teleoperation, regardless of which object it holds. Policies trained by imitation may learn these differences in timing and coordination, which could contribute to the advantage for right-hand insertion. This interpretation remains tentative because other factors, such as object placement, may also influence the trajectories.

\subsubsection{Shelf Stocking}
\label{exp:shelf-stocking}

\begin{figure}[!htb]
\centering
\captionsetup[subfigure]{skip=2pt,font=small}
\begin{subfigure}[t]{0.323\linewidth}
    \centering
    \includegraphics[width=\linewidth]{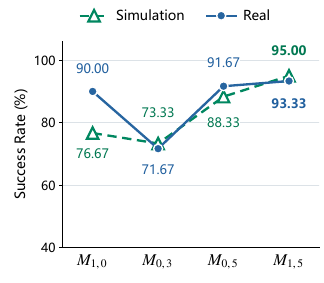}
    \caption{Task success rate}
    \label{fig:stocking-sr}
\end{subfigure}
\hfill
\begin{subfigure}[t]{0.323\linewidth}
    \centering
    \includegraphics[width=\linewidth]{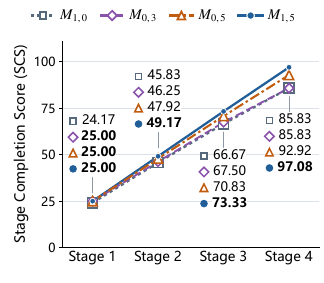}
    \caption{SCS in simulation}
    \label{fig:stocking-scs-simulation}
\end{subfigure}
\hfill
\begin{subfigure}[t]{0.323\linewidth}
    \centering
    \includegraphics[width=\linewidth]{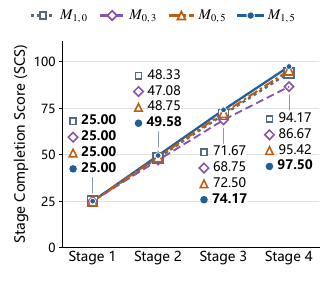}
    \caption{SCS on real robots}
    \label{fig:stocking-scs-real}
\end{subfigure}
\caption{Task success rates (SR) and stage completion scores (SCS) for Shelf Stocking.}
\label{fig:sim2real-1}
\end{figure}

Figure~\ref{fig:sim2real-1} presents the evaluation results for Shelf Stocking across four data configurations. We compare task success rates in simulation and on real robots and examine the stage completion scores across the four stages to investigate how the source and scale of demonstration data affect performance throughout task execution. At each stage, we compute the mean score across all valid trials by capping the score of each trial at the maximum cumulative score for that stage, as specified in Table~\ref{tab:stage-scoring}.

As shown in Figure~\ref{fig:stocking-sr}, increasing the amount of synthetic training data from three to five units ($M_{0,3}$ to $M_{0,5}$) improves real-world performance on Shelf Stocking.
Figure~\ref{fig:stocking-scs-real} provides further insight into this improvement.
The largest reduction in failures occurs after the robot successfully grasps the second product.
With synthetic demonstrations alone, $M_{0,5}$ achieves a success rate comparable to that of the real-only baseline $M_{1,0}$.
Although the mixed-data model $M_{1,5}$ achieves the highest success rate on Shelf Stocking, adding the same amount of synthetic data to a fixed real-data budget yields a considerably smaller improvement on Shelf Stocking than on Fill Pen Holder.
This difference may be partly explained by the already high baseline success rate on Shelf Stocking (90.00\%), which leaves limited room for further improvement.
An interesting direction for future work is to investigate how the benefits of synthetic demonstrations vary across tasks and with the scale of real-world training data.

Under the current simulation settings, simulation and real-world evaluation yield the same ranking of the four models in terms of task success rate (Figure~\ref{fig:stocking-sr}).
The stage completion scores also exhibit similar trends across the two environments (Figures~\ref{fig:stocking-scs-simulation} and~\ref{fig:stocking-scs-real}).
Across Shelf Stocking and Fill Pen Holder, we observe that the degree of agreement between simulated and real-world performance varies with the task and training data configuration.
For example, on Shelf Stocking, the real-only model $M_{1,0}$ achieves a lower success rate in simulation than on the real robot, while the three models fine-tuned with synthetic demonstrations exhibit smaller discrepancies.
During simulated trials, we observed that products occasionally slipped from the gripper during transport despite sustained closing commands.
This phenomenon may partly reflect the difficulty of accurately reproducing real-world contact interactions between the gripper and the products.
Grasping strategies learned solely from real-robot demonstrations may be less stable under simulated contact conditions, whereas exposure to synthetic demonstrations may help policies adapt to such conditions.
One factor that may affect grasp stability in simulation is the collision representation of the products, which we further investigate in Section~\ref{sec:collision-representation}.
While simulation can provide useful insights into relative policy performance, accurately predicting real-world performance across tasks and training settings remains an open challenge.

\subsubsection{Shelf Picking}
Table~\ref{tab:retail-shelf-unloading} summarizes the real-world results for Shelf Picking.
The synthetic-only model $M_{0,5}$ achieves a higher task success rate than the real-only baseline $M_{1,0}$, demonstrating effective sim-to-real transfer on this task.
Both mixed-data models achieve even higher task success rates while using the same amount of real-robot training data as $M_{1,0}$, with $M_{1,10}$ performing best overall.
To understand why $M_{0,5}$ outperforms $M_{1,0}$ despite its lower mean Stage~1 score, we compare the two models' success rates on trials in which the robot attempts to grasp the requested product.
The conditional success rate is 99.10\% for $M_{0,5}$ and 83.90\% for $M_{1,0}$, and exceeds 98\% for both mixed-data models.
These results suggest that, under the current experimental setup, synthetic demonstrations may help the robot complete the pick-and-place sequence more reliably once it attempts to grasp the requested product.


\begin{table}[!htbp]
  \centering
  \small
  \caption{Real-world performance on Shelf Picking with the Galaxea R1 Pro.}
  \label{tab:retail-shelf-unloading}
  \setlength{\tabcolsep}{4pt}
  \renewcommand{\arraystretch}{1.06}
  \begin{tabular*}{\linewidth}{@{\extracolsep{\fill}}lcccc@{}}
    \toprule
    & Task success rate
    & \multicolumn{2}{c}{Stage completion score (SCS)}
    & Conditional success rate \\
    \cmidrule(lr){2-2}\cmidrule(lr){3-4}\cmidrule(l){5-5}
    Model & SR (\%)
    & \makebox[.14\linewidth]{Stage~1}
    & \makebox[.14\linewidth]{Stage~2}
    & Success given attempt (\%) \\
    \midrule
    $M_{1,0}$  & 82.50 & 49.17 & 90.42 & 83.90 \\
    $M_{0,5}$  & 91.67 & 46.25 & 92.08 & 99.10 \\
    $M_{1,5}$  & 95.83 & 48.33 & 96.25 & 99.14 \\
    $M_{1,10}$ & \textbf{98.33} & \textbf{50.00}
               & \textbf{99.17} & 98.33 \\
    \bottomrule
  \end{tabular*}
  \par\smallskip
  \begin{minipage}{\linewidth}
    \footnotesize\raggedright
    We report mean cumulative scores. A documented attempt
    to grasp the requested product earns 50 points (Stage~1).
    Placing it in the basket adds 50 points (Stage~2).
    Among trials that reach Stage~1, \emph{success given attempt}
    is the percentage that reach Stage~2.
    In one $M_{1,0}$ trial, data capture failed to start.
    We count that trial as a failure with zero points.
  \end{minipage}
\end{table}

\subsection{Effect of Trajectory Generation}

In this section, we evaluate the effectiveness of automatically generated demonstrations for real-world policy learning.
On Shelf Stocking, we compare the real-world performance of policies fine-tuned on automatically generated and teleoperated demonstrations collected in simulation.
We use the \(M_{0,3}\) policy from the sim-to-real experiment in Section~\ref{exp:shelf-stocking} as the teleoperation baseline and fine-tune another \mbox{OpenWAM} policy using automatically generated demonstrations.
The two datasets contain the same number of simulated demonstrations and differ only in the robot trajectories.

\begin{table}[!htbp]
  \centering
  \small
  \caption{Real-world performance of \(M_{0,3}\) on {Shelf Stocking}.}
  \label{tab:ablation-trajectory}
  \setlength{\tabcolsep}{4pt}
  \renewcommand{\arraystretch}{1.15}
  \begin{tabular*}{\linewidth}{@{\extracolsep{\fill}}lcc@{}}
    \toprule
    Trajectory source & Successful trials & Success rate (\%) \\
    \midrule
    Human teleoperation  & 43/60 & 71.67 \\
    Automatic generation & 45/60 & 75.00 \\
    \bottomrule
  \end{tabular*}
\end{table}

\begin{figure}[!htbp]
  \centering
  \includegraphics[width=0.9\linewidth]{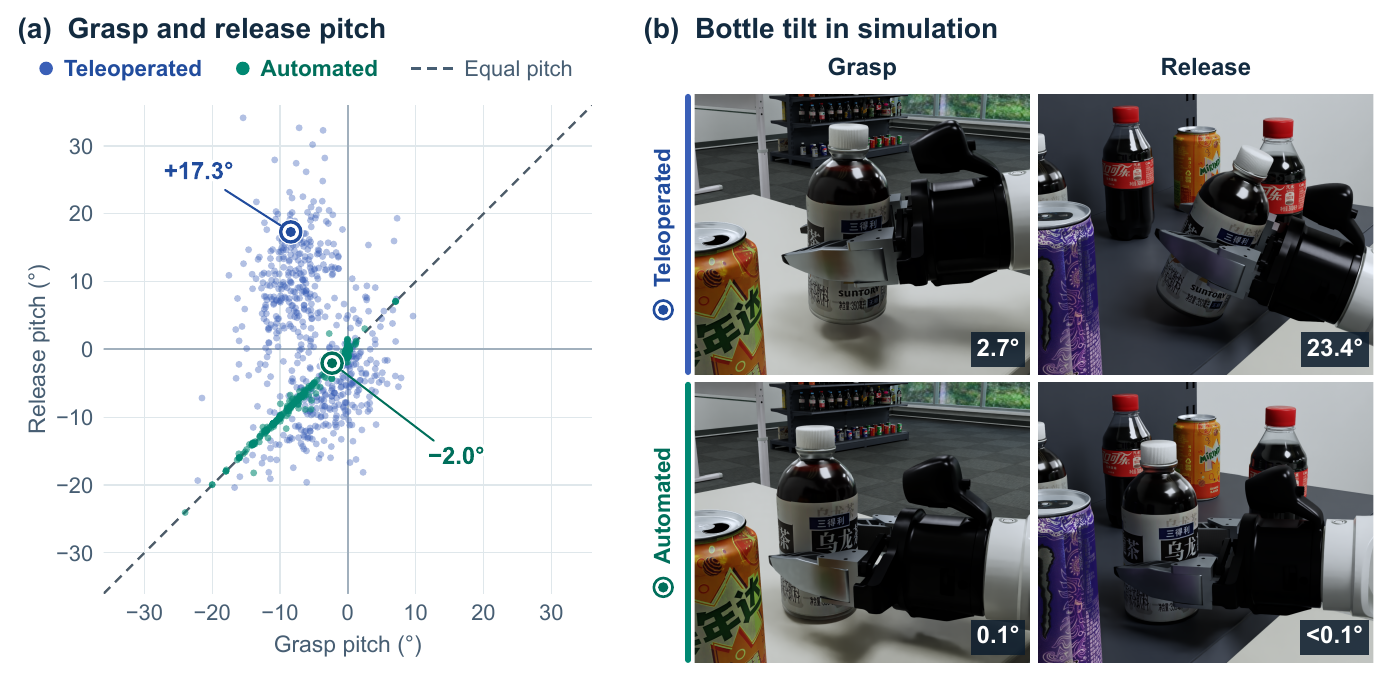}
  \caption{Upper-shelf transfers in simulation.
  (a) Gripper pitch at grasp and release. The dashed line indicates equal pitch.
  The two highlighted points are labeled with their release pitch.
  (b) Bottle tilt from vertical at grasp and release in the teleoperated and automated examples.}
  \label{fig:stocking-grasp-release}
\end{figure}

As shown in Table~\ref{tab:ablation-trajectory}, the policy fine-tuned on automatically generated demonstrations achieves a slightly higher real-world success rate on Shelf Stocking than the teleoperation baseline.
Given the reduced reliance on manual operation discussed in Section~\ref{sec:trajectorycomparison}, these results suggest that automated trajectory generation offers a practical alternative to human teleoperation while maintaining comparable real-world performance for this task.
Figure~\ref{fig:stocking-grasp-release} illustrates why controlling gripper pitch is particularly important in Shelf Stocking, where both products must remain upright after release.
In the simulated upper-shelf transfers shown in Figure~\ref{fig:stocking-grasp-release}(a), the automatically generated demonstrations cluster near the diagonal, indicating that gripper pitch at release closely matches that at grasp.
For similar grasp angles, release pitch varies more widely under teleoperation.
In the examples shown in Figure~\ref{fig:stocking-grasp-release}(b), the bottle is nearly upright at grasp in both demonstrations.
At release, its tilt is \(23.4^\circ\) with teleoperation and less than \(0.1^\circ\) with automatic generation.
For products grasped upright, maintaining a similar gripper pitch at grasp and release may help the robot place the product with its base flat on the shelf, reducing the risk of tipping.

\subsection{Effects of Asset Representation}
\subsubsection{Object Appearance}

We examine how the appearance of simulated products affects both sim-to-real transfer and closed-loop policy evaluation in Shelf Stocking.
In this task, the goal is to place each product directly in front of its counterpart in the rear row.
As product locations vary across episodes, visual details on the packaging can help the robot distinguish similarly shaped products and identify the correct shelf location.
For the same six products, we compare \project{} assets with those generated by TRELLIS.2~\cite{xiang2025trellis2}.
For sim-to-real transfer, we generate simulated demonstrations using each asset set, train a separate OpenWAM policy under the \(M_{0,5}\) configuration, and evaluate both policies on the real robot.
In closed-loop simulation, we evaluate the same \(M_{1,0}\) policy, trained exclusively on real-robot demonstrations, with both asset sets.

\begin{figure}[!htbp]
\centering
\includegraphics[width=0.9\linewidth]{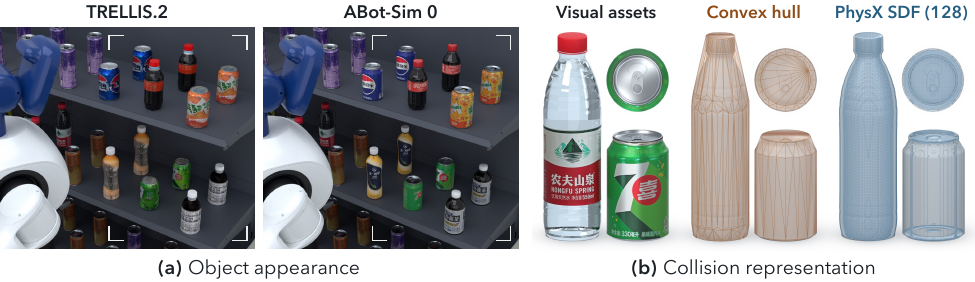}
\caption{Object appearance and collision representation. (a) The same shelf scene is rendered with TRELLIS.2 and \project{} assets. (b) The wireframes show convex hulls in orange and SDF surfaces in blue.}
\label{fig:appearance-collision}
\end{figure}

In both experiments, we observe somewhat higher success rates with \project{} assets than with TRELLIS.2 assets (Table~\ref{tab:ablation-appearance}).
As illustrated in Figure~\ref{fig:appearance-collision}(a), \project{} reproduces text and graphics on product packaging more clearly than TRELLIS.2.
The \(M_{0,5}\) policy trained with \project{} assets may learn to distinguish similarly shaped products by their packaging and use the same visual cues to locate their counterparts on the real shelf.
Similarly, preserving these details during simulated evaluation may help the \(M_{1,0}\) policy recognize visual cues learned from real-robot demonstrations.

\begin{table}[!htbp]
\centering
\small
\captionsetup{skip=5pt}
\setlength{\tabcolsep}{3pt}
\renewcommand{\arraystretch}{1.15}
\caption{Shelf Stocking success rates. (a)~We train one \(M_{0,5}\) policy per asset set and test both on the real robot. (b)~We hold the \(M_{1,0}\) policy fixed and vary the asset set during closed-loop simulation. The 76.67\% success rate for \project{} is also reported in Table~\ref{tab:ablation-collision}(b).}
\label{tab:ablation-appearance}
\begin{minipage}[t]{.475\linewidth}
\centering
\textbf{(a) Sim-to-real}\par\vspace{4pt}
\begin{tabular*}{\linewidth}{@{\extracolsep{\fill}}lc@{}}
\toprule
Training assets & Real-world success rate (\%) \\
\midrule
TRELLIS.2 & 80.00 \\
\project{} & 91.67 \\
\bottomrule
\end{tabular*}
\end{minipage}\hfill%
\begin{minipage}[t]{.475\linewidth}
\centering
\textbf{(b) Real-to-sim}\par\vspace{4pt}
\begin{tabular*}{\linewidth}{@{\extracolsep{\fill}}lc@{}}
\toprule
Evaluation assets & Simulation success rate (\%) \\
\midrule
TRELLIS.2 & 66.67 \\
\project{} & 76.67 \\
\bottomrule
\end{tabular*}
\end{minipage}
\end{table}

\FloatBarrier

\subsubsection{Collision Representation}
\label{sec:collision-representation}
We examine the effects of collision representation in two retail tasks, focusing on sim-to-real transfer in Shelf Picking and the agreement between simulated and real-world policy performance in Shelf Stocking. As shown in Figure~\ref{fig:appearance-collision}(b), the surface represented by the signed distance field
(SDF) follows the original contour of the bottle neck,
whereas the convex hull bridges the indentation beneath
the cap. This difference can change where the gripper contacts
the bottle.

\blocktitle{Shelf Picking.} We generate two sets of simulated demonstrations, one using SDFs and the other using convex hulls.
We fine-tune a separate \mbox{OpenWAM} policy on each set under the \(M_{0,5}\) configuration.
As shown in Table~\ref{tab:ablation-collision}(a), the two policies achieve real-world success rates of 76.67\% and 73.33\%, respectively.
These results suggest that the choice of collision representation for generating simulated training data has little effect on real-world performance in this setting.

\blocktitle{Shelf Stocking.}
We evaluate four policies in closed-loop simulation using SDFs computed from either the original object geometry or its convex hull approximation. For each policy, we run the same 60 test cases under both configurations, keeping the model weights and material properties fixed. As shown in Table~\ref{tab:ablation-collision}(b), the ranking by simulated success rate more closely matches the real-world ranking when using convex hull approximations. Simulated success rates change little for \(M_{0,3}\) and \(M_{0,5}\), which are fine-tuned solely on simulated demonstrations. For \(M_{1,0}\) and \(M_{1,5}\), whose fine-tuning data include real-world demonstrations, simulated success rates increase and move closer to their real-world counterparts. For these two policies, we also observe fewer drops during transport with the convex hull approximations. On the real robot, the finger pads and product packaging can deform to accommodate small variations in grasp pose. In rigid-body simulation, even a slight displacement of the product relative to the gripper can bring a local indentation under a finger pad and disrupt contact. By bridging these indentations, convex hull approximations may allow the gripper to maintain contact on both sides of the product over a wider range of relative poses. This increased tolerance to grasping errors may partly compensate for the lack of material compliance in rigid-body simulation, contributing to the higher simulated success rates. Policies fine-tuned solely on simulated demonstrations may be less sensitive to these changes because their training data already favor grasps that are stable with the original collision geometry.

\begin{table}[!htb]
  \centering
  \small
  \captionsetup{skip=5pt}
  \caption{Effect of collision geometry on task success rate (SR).
  We compute \(\Delta\mathrm{SR}\) in percentage points (pp)
  before rounding, relative to SDFs in (a) and the original
  geometry in (b).}
  \label{tab:ablation-collision}
  \setlength{\tabcolsep}{3pt}
  \renewcommand{\arraystretch}{1.15}

  \begin{tabular*}{\linewidth}{@{\extracolsep{\fill}}lccr@{}}
    \toprule
    \multicolumn{4}{@{}l@{}}{
      \makebox[11em][l]{\textbf{(a) Shelf Picking}}
      Real-world evaluation of \(M_{0,5}\) on \mbox{7UP} cans
      (30 trials per policy)
    } \\
    \midrule
    Collision geometry for data generation
      & Successful trials
      & Real SR (\%)
      & \(\Delta\mathrm{SR}\) (pp) \\
    \midrule
    SDFs         & 23/30 & 76.67 & --- \\
    Convex hulls & 22/30 & 73.33 & \(-3.33\) \\
    \bottomrule[0.5pt]
  \end{tabular*}
  \par\vspace{3pt}

  \begin{tabular*}{\linewidth}{@{\extracolsep{\fill}}lcccr@{}}
    \multicolumn{5}{@{}l@{}}{
      \makebox[11em][l]{\textbf{(b) Shelf Stocking}}
      Closed-loop evaluation in simulation
      (60 trials per policy)
    } \\
    \midrule
    Policy
      & Real SR (\%)
      & Original geometry\textsuperscript{*} (\%)
      & Convex hull approximation\textsuperscript{\dag} (\%)
      & \(\Delta\mathrm{SR}\) (pp) \\
    \midrule
    \(M_{1,0}\) & 90.00 & 51.67 & 76.67 & \textbf{+25.00} \\
    \(M_{0,3}\) & 71.67 & 71.67 & 73.33 & \(+1.67\) \\
    \(M_{0,5}\) & 91.67 & 88.33 & 88.33 & 0.00 \\
    \(M_{1,5}\) & 93.33 & 78.33 & 95.00 & \textbf{+16.67} \\
    \bottomrule
  \end{tabular*}
  \par\vspace{4pt}

  \begin{minipage}{\linewidth}
    \footnotesize\raggedright
    \textsuperscript{*}
    We use the original geometry to generate simulated
    training demonstrations for Shelf Stocking.
    \par\smallskip

    \textsuperscript{\dag}
    For the main Shelf Stocking evaluation in simulation,
    we use meshes that approximate each product's convex
    hull in the grasping region and have flatter bases.
  \end{minipage}
\end{table}

\begin{table}[htbp]
\centering
\small
\caption{Real-world results for Breakfast Preparation.}
\label{tab:breakfast-transfer}
\setlength{\tabcolsep}{3pt}
\renewcommand{\arraystretch}{1.15}
\begin{tabularx}{\linewidth}{@{}l*{2}{>{\centering\arraybackslash}X}@{}}
\toprule
Setting & Real only & Synthetic only \\
\midrule
Training demonstrations & 261 & 354 \\
\midrule
Stage~1. Place the first slice of toast & 93.8\% (15/16) & 90.9\% (10/11) \\
Stage~2. Transfer the steak from the bowl & 75.0\% (12/16) & 72.7\% (8/11) \\
Stage~3. Place the second slice of toast & 68.8\% (11/16) & 72.7\% (8/11) \\
\midrule
Task success rate (SR) & 68.8\% (11/16) & 72.7\% (8/11) \\
Mean stage completion score (SCS) & 79.17 & 78.79 \\
\bottomrule
\end{tabularx}
\par\smallskip
\begin{minipage}{\linewidth}
\footnotesize
All rates use the full set of trials for each policy. SR equals the
Stage~3 completion rate. Mean SCS is the average of the three stage
completion percentages before rounding.
\end{minipage}
\end{table}

\subsection{Additional Experiments with Dexterous Hands}
\label{sec:additional-manipulation-tasks}

We extend our real-world evaluation from two-finger grippers to five-fingered dexterous hands.
Using Breakfast Preparation as a representative multi-stage bimanual task, we investigate whether a policy fine-tuned solely on synthetic demonstrations can successfully perform this task on a real robot.

\blocktitle{Hardware Platform.}
We use a TianJi Marvin Pro (M6-696) dual-arm robot equipped with two five-fingered dexterous hands (Wuji SuperDex Hand~2.2). Each arm has 7~DoF and each hand has 20~DoF, giving the robot 54~DoF in total.

\blocktitle{Task and Evaluation Criteria.}
The robot assembles a steak sandwich in three stages. The left hand transfers a slice of toast from the toaster to a plate. The right hand places a steak from a deep bowl on the toast, and the left hand adds the second slice. The robot may retry grasps autonomously. The task success rate (SR) is the fraction of trials in which the robot places all three items on the plate in that order, regardless of their final arrangement. Each completed transfer contributes one third of the 100-point stage completion score (SCS). Failed and unreached stages earn no credit.

\blocktitle{Real-World Results.}
As shown in Table~\ref{tab:breakfast-transfer}, the two policies achieve similar task success rates and mean stage completion scores in real-world evaluations.
Despite the limited number of evaluation trials, these results provide preliminary evidence that a policy fine-tuned exclusively on synthetic demonstrations can successfully perform this multi-stage dexterous bimanual task on a physical robot.


\FloatBarrier

\section{Conclusion and Limitations}
\label{sec:discussion}

\subsection{Conclusion}
\label{sec:conclusion}

We presented \project{} and demonstrated the effectiveness of synthetic demonstrations generated with interactive 3D assets for real-world robot learning.
Our experiments showed that OpenWAM can achieve effective sim-to-real transfer using only synthetic demonstrations for task-specific fine-tuning.
With the real-data budget held fixed, adding synthetic demonstrations improved performance across all three primary tasks, although the magnitude of the improvement varied across tasks.
Our results also suggest that automated trajectory generation can reduce reliance on human teleoperation while maintaining comparable real-world performance on Shelf Stocking.

Our experiments suggest that, beyond providing manipulation experience at scale, simulation can help assess the relative performance of candidate policies.
However, accurately predicting real-world performance across different tasks and settings remains a challenge.
Improving the reliability of simulation-based evaluation could further support policy selection and the identification of failure modes.
These failure modes could in turn guide the generation of targeted demonstrations, enabling policies to be refined and reevaluated before deployment.

\subsection{Experimental Limitations}
\label{sec:limitations}

\blocktitle{Asset and scene diversity.}
Our experiments primarily focus on rigid-object manipulation, including grasping, transport, placement, and insertion. Although \project{} includes assets representing fabrics and liquids, sim-to-real transfer for tasks involving complex deformation or fluid dynamics, such as folding clothes and pouring liquids, requires further investigation. While our experiments incorporate variations in object poses and shelf arrangements, the impact of broader diversity in object categories, geometry, appearance, and scene layouts on policy generalization at a fixed training set size remains to be systematically evaluated.

\blocktitle{Data scale and composition.}
Our experiments cover a limited range of training data scales and configurations.
For a given task, it remains unclear whether and when performance plateaus as more synthetic demonstrations are added, and whether their benefits persist as the real-world training set grows.
The optimal mix of real and synthetic demonstrations at a fixed dataset size and the extent to which simulation can reduce real-world data requirements for a target success rate also remain open questions.

\blocktitle{Reliability of simulation-based evaluation.}
To what extent simulation-based evaluation can reliably reflect the real-world performance of robot policies remains an open question.
Further studies across a broader range of tasks, robot platforms, and policies are needed to assess the ability of simulation to predict real-world success rates, preserve policy rankings, and reproduce real-world failure modes.

\clearpage
\FloatBarrier
\clearpage
\section{Contributions}
\label{sec:contributions}

\textbf{Core contributor (ordered by name):} Yumin Liu, Zeyu Shen, Zhiming Sun, Luyang Tang, Zijian Wang, Xu Yan, Xinran Zhang, Zheng Zhang

\textbf{Algorithm:} Jiawei Zhang, Zhongxu Sun, Yongchang Zhang, Wenjie Chang, Zhan Li, Yunwei Zhang, Yu Liu, Jiaqi Chen, Yilun Chen

\textbf{Data:} Haozhe Shi, Kai Tao, Zheng Wu

\textbf{Engineering:} Kangning Liu, Zengye Ge, Junnan Lai

\textbf{Hardware:} Yue Zheng, Jianwei He, Yue Chen

\textbf{Test:} Zeqian Ye, Lili Yang, Xiaolong Xu

\textbf{Project Leader:} Mingchao Sun, Hongyu Pan

\textbf{Project Sponsor:} Mu Xu, Jian Zhang, Baoquan Chen, Ning Guo
\bibliographystyle{IEEEtran}
\bibliography{references}
\clearpage
\appendix
\end{document}